\documentclass[10pt,twocolumn,letterpaper]{article}

\usepackage[pagenumbers]{cvpr} 

\usepackage{booktabs}
\usepackage{multirow}
\usepackage{graphicx}
\usepackage{float}
\usepackage{stfloats}
\usepackage{placeins}

\definecolor{cvprblue}{rgb}{0.21,0.49,0.74}
\usepackage[pagebackref,breaklinks,colorlinks,allcolors=cvprblue]{hyperref}
\usepackage{multirow}

\def\confName{CVPR}
\def\confYear{2027}

\title{UniTra: Learning Unified Transition Representations for Latent World Models}

\author{
Chensheng Wang$^{1}$\qquad Yunfan Li$^{1,3}$\qquad Boyun Li$^{4}$\qquad Peng Hu$^{2}$\qquad Yuanbiao Gou$^{1,3,\dagger}$\qquad Xi Peng$^{2,3}$\\
$^{1}$College of Computer Science, Sichuan University, Chengdu, China\\
$^{2}$School of Artificial Intelligence, Sichuan University, Chengdu, China\\
$^{3}$Tianfu Jincheng Laboratory, Chengdu, China\\
$^{4}$University of Macau, Macau, China\\
{\tt\small  \{wangchensheng.scu, yunfanli.gm, liboyun.gm, penghu.ml, gouyuanbiao, pengx.gm\}@gmail.com}
}

\begin{document}
\maketitle
\begingroup
\renewcommand{\thefootnote}{\fnsymbol{footnote}}
\footnotetext[2]{Corresponding author.}
\endgroup

\begin{abstract}
World models commonly learn forward dynamics by predicting future states from current states and actions. Yet the same interaction can also be formulated through inverse dynamics, which infers the action from the initial and resulting states, and backward dynamics, which infers the initial state from the action and resulting state. These formulations capture different environment dynamics underlying the same interaction, raising the question of whether they reveal a shared underlying dynamical structure. To answer this question, we propose UniTra, a transition-centric representation learning framework for latent world models. UniTra represents an interaction as a state transition and learns a unified representation across different dynamical formulations. By combining masked-transition prediction with cross-formulation consistency, UniTra encourages the learned representations to capture the underlying dynamical structure shared across different formulations. The resulting representation supports multiple dynamics readouts, including forward prediction, inverse action inference, and backward state inference. Extensive experiments provide empirical evidence for a shared, learnable dynamical structure across these formulations and demonstrate the effectiveness of UniTra in latent world modeling and goal-conditioned planning. Code will be available on GitHub.
\end{abstract}    
\section{Introduction}
\label{sec:intro}

Consider a robot pushing a box across a table. This interaction involves an initial state, an action applied by the robot, and a resulting state, which together define a state transition $T_t=(z_t,a_t,z_{t+1})$. Interestingly, the same interaction can be formulated in three different ways, depending on which two components are given. Given the initial state and the action, we can predict the resulting state. Given the initial and resulting states, we can infer the action that may have caused the transition. Given the action and the resulting state, we can infer the possible initial states. These are not three different events, but three different formulations of the environment dynamics underlying the same interaction.

\begin{figure}[!t]
\centering
\includegraphics[width=\linewidth]{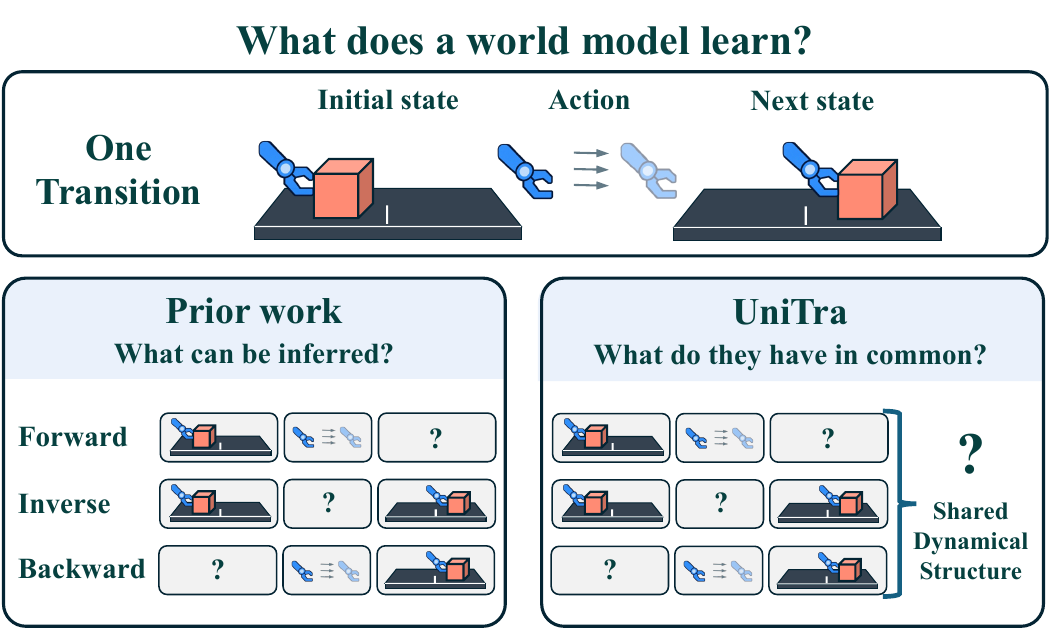}
\caption{\textbf{Motivation.} When a robot pushes a box, the initial state, action, and resulting state together define a single transition. Prior work studies how each component can be inferred from the other two. Forward dynamics predicts the resulting state, inverse dynamics infers a plausible action, and backward dynamics infers a possible initial state. UniTra asks whether these three formulations of the same transition reveal a shared dynamical structure and how a world model can learn to represent it.}
\label{fig:overview}
\end{figure}

Although these formulations differ in which components are given and which are inferred, they all refer to the same underlying interaction process. Each captures a different aspect of the interaction dynamics: how an action affects the environment, what action caused the observed state change, what initial state could have led to the observed outcome. This observation raises a fundamental scientific question: \textbf{Do different dynamical formulations of the same interaction reveal a shared underlying dynamical structure?} Addressing this question is important for world models, as it shifts the focus beyond predicting future states toward characterizing the underlying dynamics that govern environmental interactions.

However, existing world models predominantly formulate transition learning as a forward prediction task, estimating the next state from the current state and action, \textit{i.e.}, $z_{t+1}=f_\theta(z_t,a_t)$~\cite{worldmodels,planet,dreamer}. This formulation provides a direct objective for learning forward dynamics and supports model-based planning through latent-space rollouts~\cite{lewm,dinowm,pldm,tdmpc,vjepa2}. Beyond forward prediction, inverse and backward dynamics have also been explored in previous studies~\cite{smwm,acmtm,unstable,playvirtual,lewam,cadm,bmpo,idpretraining,bit,sigmalewm}. These formulations have been incorporated into world models for various purposes, including regularizing latent representations~\cite{pldm,smwm}, preserving action-relevant information~\cite{acmtm,unstable}, and enabling bidirectional rollouts~\cite{bmpo}. While these studies demonstrate the utility of inverse and backward dynamics, they primarily employ them as auxiliary training objectives or to support specific predictive capabilities and downstream tasks~\cite{smwm,acmtm,unstable,playvirtual,lewam}. Importantly, jointly learning multiple prediction directions does not necessarily mean treating them as different dynamical formulations of the same interaction, nor does it explicitly encourage the corresponding representations to capture the underlying dynamical structure shared across these formulations. Consequently, whether different dynamical formulations of the same interaction reveal a shared underlying dynamical structure, and how this structure can be consistently represented, remain underexplored.

To answer this question, we propose UniTra, a transition-centric representation learning framework for latent world models that aims to capture the dynamical structure shared across different formulations of the same interaction. Rather than treating forward, inverse, and backward dynamics merely as separate prediction tasks, UniTra treats the state transition $T_t=(z_t,a_t,z_{t+1})$ as a unified entity and learns a shared representation across its different formulations. Specifically, we construct three masked views by masking one component of the transition at a time, each corresponding to one of the three dynamical formulations, and encode them using a shared model. We train the model with two objectives: masked-transition prediction, which enables unified learning across the dynamical formulations, and cross-formulation consistency, which encourages the learned representations to capture the shared dynamical structure. Together, these objectives yield a representation centered on the transition itself, rather than tied to any particular direction of inference. This allows the learned representation to support multiple dynamics readouts, including forward prediction, inverse action inference, and backward state inference. 

Overall, the contributions of this work are summarized as follows:
\begin{itemize}
    \item We identify and formulate an underexplored problem in world models: whether different dynamical formulations of the same interaction share a common underlying dynamical structure and how such structure can be learned.
    \item We introduce UniTra, a transition-centric representation learning framework that unifies learning across different dynamical formulations, enabling a shared representation for multiple dynamics readouts.
    \item We conduct extensive experiments to investigate the existence and learnability of shared dynamical structures and demonstrate the effectiveness of UniTra in latent world modeling and goal-conditioned planning.
\end{itemize}
\section{Related Work}
\label{sec:related_work}

In this section, we briefly review related work on dynamics learning in latent world models, as well as masked prediction and consistency learning.

\subsection{Dynamics Learning in Latent World Models}

Latent world models encode observations into compact latent states and learn transition dynamics in the latent space, enabling future prediction and model-based planning~\cite{worldmodels,planet,dreamer,tdmpc,mwm}. Most existing approaches primarily focus on forward dynamics, predicting the next latent state from the current state and action~\cite{lewm,dinowm,pldm,planet,dreamer,tdmpc}. Recent works have also explored joint world and action modeling to facilitate planning and control~\cite{lewam,smart}.

Beyond forward prediction, inverse and backward dynamics have also been explored in latent world models. Inverse dynamics infer actions from consecutive states~\cite{poke,cloud} and have been used to regularize latent representations and preserve action-relevant information~\cite{smwm,acmtm,unstable,idpretraining,icm,wam}. Specifically, SMWM~\cite{smwm} employs inverse dynamics regularization to prevent representation collapse and encourage action-aligned representations, while AC-MTM~\cite{acmtm} introduces contrastive inverse dynamics to learn control-relevant representations. Toso et al.~\cite{unstable} further demonstrate that inverse dynamics can help preserve controllable unstable modes in latent representations. Backward dynamics, in turn, infer preceding states from actions and resulting states~\cite{cadm,bmpo,playvirtual}. For example, PlayVirtual~\cite{playvirtual} employs a backward dynamics model to construct cycle-consistent virtual trajectories for reinforcement learning.

Although these studies demonstrate the utility of different dynamical formulations, they primarily exploit them to improve specific representation properties, predictive capabilities, or downstream tasks. The common dynamical structure underlying these formulations, however, remains largely unexplored.

\subsection{Masked Prediction and Consistency Learning}

Masked prediction has become a widely adopted paradigm for self-supervised representation learning~\cite{maskdp,ijepa,unimask,mtm}. Masked Autoencoders (MAE)~\cite{mae} learn visual representations by reconstructing masked image patches, while VideoMAE~\cite{videomae} extends masked prediction to spatiotemporal representation learning. Meanwhile, consistency-based learning encourages representations of different views of the same data to capture consistent information~\cite{spr,vcd}. Representative approaches include BYOL~\cite{byol}, SimSiam~\cite{simsiam}, and VICReg~\cite{vicreg}, which employ different mechanisms to promote representation invariance while preventing representation collapse.

UniTra brings these principles to transition-centric dynamics learning. It treats a state transition as a unified entity and constructs three masked views by masking one component at a time, corresponding to forward, inverse, and backward dynamics. A shared model learns across these views, while cross-formulation consistency encourages their representations to capture the dynamical structure common to the underlying interaction. Together, these objectives unify learning across different dynamical formulations and yield a transition-centric representation that is not tied to any particular prediction direction.
\section{Method: UniTra}
\label{sec:method}

In this section, we first formalize the learning problem, and then present UniTra's architecture and training objectives.

\subsection{Problem Formulation}
\label{sec:problem-formulation}

We consider a state transition $T_t=(z_t,a_t,z_{t+1})$, where $z_t$, $a_t$, and $z_{t+1}$ denote the initial state, the action, and the resulting state, respectively. The same transition admits three dynamical formulations depending on which two components are observed and which is inferred:
\begin{equation}
\begin{aligned}
&\mathcal{F}\text{orward dynamics:}\quad &(z_t,a_t)\rightarrow z_{t+1},\\
&\mathcal{I}\text{nverse dynamics:}\quad &(z_t,z_{t+1})\rightarrow a_t,\\
&\mathcal{B}\text{ackward dynamics:}\quad &(a_t,z_{t+1})\rightarrow z_t.
\end{aligned}
\end{equation}
Although their conditional inputs and prediction targets differ, all three formulations describe the same underlying transition. 

This raises the central question of whether different dynamical formulations of the same interaction reveal a shared underlying dynamical structure. \textit{If these formulations reveal such a structure, their representations should exhibit consistency in a common representation space while retaining sufficient information to support their respective dynamics readouts}. This leads to two requirements for learning such a shared representation: representation consistency and prediction sufficiency.

To formalize these requirements, let $\mathcal{R}=\{\mathcal{F},\mathcal{I},\mathcal{B}\}$ denote the three dynamical formulations. For each formulation $r\in\mathcal{R}$, let $(x_t^{(r)},y_t^{(r)})$ denote the observed components and the component to be inferred, respectively. We further introduce a shared representation mapping $\phi$ that maps the conditional input under each formulation into a common representation space $\mathcal{H}$:
\begin{equation}
h_t^{(r)}=\phi(x_t^{(r)}), \quad h_t^{(r)}\in \mathcal{H}.
\label{eq}
\end{equation}

\textbf{Representation Consistency.} If different formulations reveal a shared underlying dynamical structure, their representations should capture the common  transition information. We characterize this requirement through the discrepancy between representations of the same transition under different formulations:
\begin{equation}
\mathcal{R}_{\mathrm{align}} =\mathbb{E}_{T_t} \left[ \frac{1}{3} \sum_{r<s} d\left(h_t^{(r)},h_t^{(s)}\right) \right],
\end{equation}
where $r,s\in\mathcal{R}$ and $r<s$ ensures that each pair of distinct formulations is considered exactly once, while $d(\cdot,\cdot)$ measures the discrepancy between representations in the common space.

\textbf{Prediction Sufficiency.} Each transition representation must also retain sufficient information to support its corresponding dynamics readout. For each formulation $r\in\mathcal{R}$, the readout $\pi_r$ uses the representation to predict the missing component,
\begin{equation}
\hat y_t^{(r)} = \pi_r(h_t^{(r)}).
\end{equation}
We define the predictive risk as the expected average loss across the three formulations,
\begin{equation}
\mathcal{R}_{\mathrm{pred}} = \mathbb{E}_{T_t} \left[ \frac{1}{3}\sum_{r\in\mathcal{R}}
\ell\left( \hat y_t^{(r)}, y_t^{(r)} \right) \right],
\end{equation}
where $\ell$ measures the prediction error.

Taken together, these two requirements lead to the following constrained optimization problem for learning a shared representation of the transition dynamics:
\begin{equation}
\min_{\phi,\,\{\pi_r\}_{r\in\mathcal{R}}} \; \mathcal{R}_{\mathrm{align}}
\quad \text{subject to} \quad
\mathcal{R}_{\mathrm{pred}} \leq \epsilon,
\end{equation}
where $\epsilon$ is the maximum admissible predictive risk.

\subsection{Architecture Overview}

\begin{figure*}[t]
    \centering
    \includegraphics[width=\textwidth]{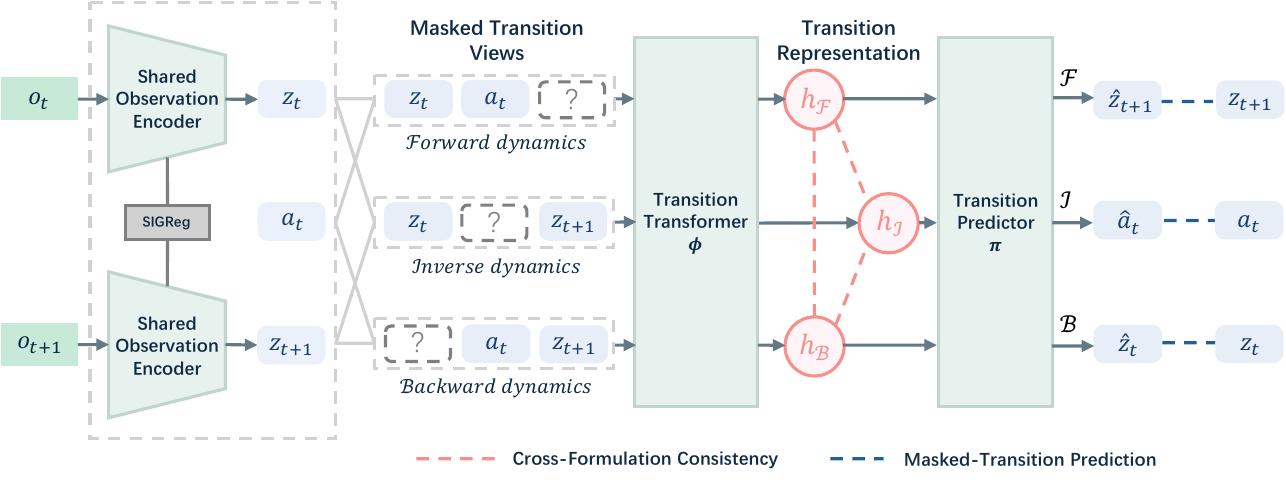}
    \caption{\textbf{UniTra architecture.} A shared observation encoder maps consecutive observations to latent states, which together with the action form a transition $(z_t, a_t, z_{t+1})$. Masking one component at a time yields three views of the same transition, corresponding to forward, inverse, and backward dynamics. A shared transition Transformer $\phi$ encodes each view. Masked-transition prediction (blue dashed lines) trains the corresponding readouts to predict the next latent state, the action, or the initial latent state. Cross-formulation consistency (pink dashed lines) aligns the three representations to capture dynamical structure shared across views, while SIGReg regularizes the latent states.}
    \label{fig:arch}
\end{figure*}

We first construct a common representation space $\mathcal{H}$ for the three dynamical formulations. To this end, UniTra uses a shared architecture to encode different views of the same transition and support their respective dynamics readouts. As illustrated in Fig.~\ref{fig:arch}, the architecture mainly consists of an observation encoder, a transition encoder, and a transition predictor.

Given an observation-action transition $(o_t,a_t,o_{t+1})$, a shared observation encoder $E$ maps the initial and resulting observations to latent states:
\begin{equation}
z_t = E(o_t), \quad z_{t+1} = E(o_{t+1}).
\end{equation}
Together with the action $a_t$, these latent states form the latent transition $T_t=(z_t,a_t,z_{t+1})$.

From this transition, we construct three masked views, one for each dynamical formulation $r\in\mathcal{R}$. In each view, we retain the observed components $x_t^{(r)}$ and replace the component to be inferred, $y_t^{(r)}$, with a learnable mask vector in its respective value space. We then project the three component values into a common token space and concatenate them in transition order:
\begin{equation}
\mathbf{e}_t^{(r)} = \operatorname{Concat}\left(
G_z(z_t^{(r)}), G_a(a_t^{(r)}), G_z(z_{t+1}^{(r)})
\right),
\end{equation}
where $G_z$ is a linear projection shared by the two latent states, and $G_a$ is an MLP that projects the action.

The token sequence produced by these projections serves as the input to a shared Transformer encoder~\cite{transformer}. The encoder maps each masked view to a transition representation in the common space $\mathcal{H}$:
\begin{equation}
h_t^{(r)} = \operatorname{Transformer}\left(\mathbf{e}_t^{(r)}\right), \quad h_t^{(r)} \in \mathcal{H}.
\end{equation}

Finally, a transition predictor reads out the component to be inferred from each representation in $\mathcal{H}$. For formulation $r$, the predictor implements the dynamics readout $\pi_r$, yielding
\begin{equation}
\hat y_t^{(r)} = \pi_r\left(h_t^{(r)}\right).
\end{equation}
The prediction target is the resulting state $z_{t+1}$ for forward dynamics, the action $a_t$ for inverse dynamics, and the initial state $z_t$ for backward dynamics.

\subsection{Training Objectives}

Having mapped the three masked views of each transition into the common representation space $\mathcal{H}$, we train UniTra to meet the two requirements introduced in Sec.~\ref{sec:problem-formulation}. 

\textbf{Masked-Transition Prediction.} For each formulation $r\in\mathcal{R}$, the transition predictor implements the readout $\pi_r$, which predicts the masked component $y_t^{(r)}$ from $h_t^{(r)}$. We instantiate the predictive risk $\mathcal{R}_{\mathrm{pred}}$ using the mean squared error between this prediction and the corresponding value in the original transition,
\begin{equation}
\mathcal{L}_{\mathrm{pred}}
= \mathbb{E}_{T_t} \left[
    \frac{1}{3} \sum_{r\in\mathcal{R}}
    \operatorname{MSE}\left(\pi_r(h_t^{(r)}),\, y_t^{(r)}\right)
\right].
\end{equation}
Each view is thus supervised only on the component to be inferred under its formulation.

\textbf{Cross-Formulation Consistency.} The prediction objective evaluates each representation through its own dynamics readout. To relate the three representations of the same transition, we instantiate the discrepancy in $\mathcal{R}_{\mathrm{align}}$ as the squared Euclidean distance between normalized representations. For each view, we normalize its representation as
\begin{equation}
\bar h_t^{(r)}
= \frac{h_t^{(r)}}{\max\left(\lVert h_t^{(r)}\rVert_2,\,\delta\right)},
\end{equation}
where $\delta>0$ is a small constant for numerical stability. We then average the discrepancy over the three distinct pairs of views,
\begin{equation}
\mathcal{L}_{\mathrm{con}}
= \mathbb{E}_{T_t} \left[
    \frac{1}{3} \sum_{r<s}
    \left\lVert \bar h_t^{(r)}-\bar h_t^{(s)} \right\rVert_2^2
\right].
\end{equation}
This objective encourages the three representations to align in direction, while their unnormalized values remain available to the dynamics readouts.

\textbf{Overall Objective.} We combine masked-transition prediction and cross-formulation consistency with the latent-state regularizer used in LeWM~\cite{lewm}. The overall training objective is
\begin{equation}
\mathcal{L}_{\mathrm{total}}
= \mathcal{L}_{\mathrm{pred}}
+ \lambda_{\mathrm{con}}\,\mathcal{L}_{\mathrm{con}}
+ \lambda_{\mathrm{reg}}\,\operatorname{SIGReg},
\end{equation}
where $\lambda_{\mathrm{con}}$ and $\lambda_{\mathrm{reg}}$ weight the consistency and regularization terms, respectively.
\section{Experiments}
\label{sec:experiment}

We evaluate UniTra on four continuous-control tasks to assess its goal-conditioned planning performance. To understand what UniTra learns, we ask whether representations of the same transition can be matched across formulations and whether they encode shared dynamical structure. We also examine how well distances in latent space guide goal-conditioned action selection. Ablation studies assess how UniTra’s training objectives contribute to planning performance. Additional experiments are reported in the supplementary material.

\subsection{Experimental Setup}

We briefly describe the evaluation environments and baselines below. The supplementary material provides further details on the environments and datasets (Section~\ref{app:experimental_setup}) and the implementation of each method (Sections~\ref{app:unitra_implementation} and~\ref{app:baseline_details}).

\begin{figure*}[!htbp]
\centering
\includegraphics[width=0.98\textwidth]{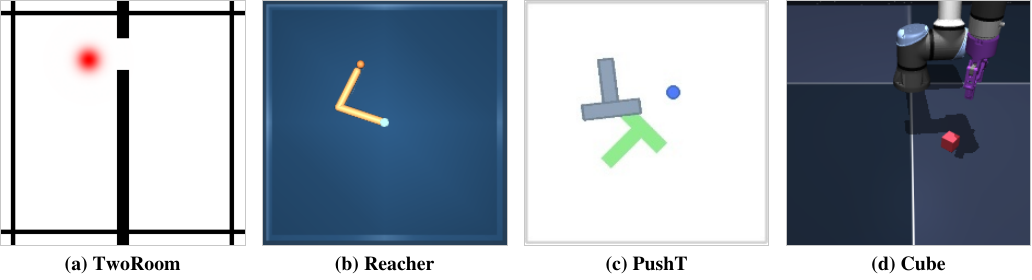}
\caption{\textbf{Evaluation environments.} Representative visual observations from each of the four continuous-control tasks. In \emph{TwoRoom}, an agent navigates between rooms. In \emph{Reacher}, a two-joint arm reaches for a target. In \emph{PushT}, the agent pushes a T-shaped object in the plane. In \emph{Cube}, a robotic arm manipulates a cube in 3D.}
\label{fig:environments}
\end{figure*}

\textbf{Evaluation Environments.} We evaluate UniTra on the four continuous-control tasks shown in Fig.~\ref{fig:environments}. The tasks cover navigation in \emph{TwoRoom}~\cite{pldm}, reaching with a two-joint arm in \emph{Reacher}~\cite{dmcontrol}, planar pushing in \emph{PushT}~\cite{diffusionpolicy, dinowm}, and three-dimensional cube manipulation in \emph{Cube}~\cite{ogbench}.

\textbf{Comparison Methods.} We compare UniTra with four latent world models. LeWM~\cite{lewm} trains a JEPA end to end to predict the next observation embedding. DINO-WM~\cite{dinowm} predicts future patch features from a frozen DINOv2 encoder~\cite{dinov2}. PLDM~\cite{pldm} combines multi-step latent prediction with inverse dynamics, while SMWM~\cite{smwm} regularizes its representations by predicting actions from consecutive latent states. For each task, we retrain all four baselines on the same data as UniTra and evaluate all models on the same test cases under identical planning settings. We omit proprioceptive inputs when evaluating DINO-WM to match our pixel-only setting. A random-action policy also serves as a reference for planning performance.

\subsection{Latent Planning Performance}
\label{sec:planning_performance}

\begin{table*}[!htbp]
    \centering
    \caption{\textbf{Latent planning performance across interaction budgets.} Each cell reports two success rates (\%). In the upper block, the two values correspond to budgets of 30 and 50 low-level control steps, respectively. In the lower block, they correspond to 70 and 90 steps, respectively. Avg.\ denotes the mean across the four tasks at each budget. The highest success rate in each column at each budget is shown in bold.}
    \label{tab:Tab1}
    \renewcommand{\arraystretch}{1.1}
    \begin{tabular*}{\textwidth}{@{\extracolsep{\fill}}lccccc@{}}
        \toprule
        \multirow{2}{*}{Method}
            & TwoRoom & Reacher & PushT & Cube & \multirow{2}{*}{Avg.} \\
            & (2D Navigation) & (Two-joint Reaching) & (Planar Pushing) & (3D Manipulation) & \\
        \midrule
        Random
            & 19.6 / 22.8 & 8.4 / 12.0 & 4.0 / 4.8 & 45.6 / 46.0 & 19.4 / 21.4 \\
        PLDM
            & 92.5 / 96.0 & 51.2 / 79.7 & 70.9 / 75.6 & 53.1 / 53.6 & 66.9 / 76.2 \\
        SMWM
            & \textbf{99.0} / 99.6 & 38.0 / 62.8 & \textbf{83.6} / 85.8 & 79.0 / 79.6 & 74.9 / 82.0 \\
        DINO-WM
            & 98.9 / \textbf{99.7} & 41.6 / 70.0 & 77.2 / 80.4 & 70.4 / 71.1 & 72.0 / 80.3 \\
        LeWM
            & 83.5 / 88.0 & 54.4 / 80.1 & 76.8 / 85.9 & 65.3 / 65.9 & 70.0 / 80.0 \\
        \textbf{UniTra}
            & 89.2 / 92.3 & \textbf{55.3} / \textbf{81.7} & 77.9 / \textbf{86.3}
            & \textbf{79.6} / \textbf{80.0} & \textbf{75.5} / \textbf{85.1} \\
        \midrule
        Random
            & 26.0 / 30.4 & 13.2 / 14.8 & 5.2 / 5.6 & 46.0 / 46.4 & 22.6 / 24.3 \\
        PLDM
            & 96.4 / 96.9 & 89.3 / 95.6 & 76.0 / 76.8 & 53.7 / 54.1 & 78.9 / 80.9 \\
        SMWM
            & 99.6 / 99.6 & 76.8 / 89.2 & 86.2 / 86.4 & 79.6 / 79.8 & 85.6 / 88.8 \\
        DINO-WM
            & \textbf{99.9} / \textbf{99.9} & 80.0 / 84.8 & 80.4 / 81.2 & 71.2 / 71.2 & 82.9 / 84.3 \\
        LeWM
            & 88.5 / 89.3 & 88.9 / 96.3 & 86.5 / 87.6 & 66.0 / 66.1 & 82.5 / 84.8 \\
        \textbf{UniTra}
            & 92.5 / 92.8 & \textbf{89.5} / \textbf{96.7} & \textbf{87.5} / \textbf{89.5}
            & \textbf{80.1} / \textbf{80.1} & \textbf{87.4} / \textbf{89.8} \\
        \bottomrule
    \end{tabular*}
\end{table*}

\begin{figure*}[t]
    \centering
    \includegraphics[width=\textwidth]{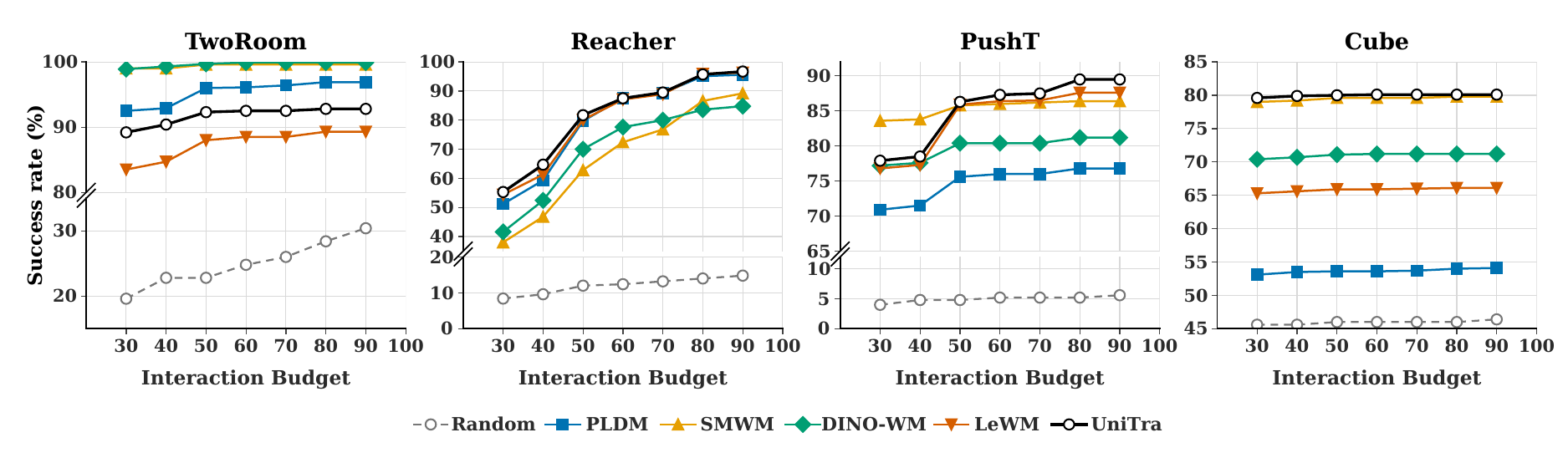}
    \caption{\textbf{Planning success as a function of interaction budget.} We report planning success rates on \emph{TwoRoom}, \emph{Reacher}, \emph{PushT}, and \emph{Cube} as the interaction budget increases from 30 to 90 low-level control steps in increments of 10. The gray dashed curve denotes the random policy. The first three panels use broken $y$-axes to show the random policy and the model-based methods together.}
    \label{fig:latent_planning_budgets}
\end{figure*}

We examine whether UniTra can use forward latent rollouts to select actions that reach the goal within a given interaction budget. For each world model, we roll out candidate action sequences from the current observation and compare their predicted endpoint embeddings with the embedding of the goal observation. Following LeWM~\cite{lewm}, we use the cross-entropy method (CEM)~\cite{cem} to optimize candidate action sequences, execute the selected actions in the environment, and replan from the resulting observation. All models use the same planning settings and test cases.

Each trial starts from an initial state and uses the observation recorded 25 low-level control steps later in the same trajectory as the goal. We vary the interaction budget from 30 to 90 low-level control steps in increments of 10. At each budget, the success rate is the fraction of trials that meet the task-specific success criterion within the allowed number of steps. For each task, we train each world model three times independently. We evaluate all models over five runs, with 50 trials per run. For each trained model, we compute the success rate over the 250 evaluation trials and report the mean across the three training runs. We use these settings throughout unless otherwise stated. Supplementary material provides further training and evaluation details.

Table~\ref{tab:Tab1} shows that UniTra achieves the highest mean success rate across the four tasks at each reported budget. Its mean success rates are 75.5\%, 85.1\%, 87.4\%, and 89.8\% at 30, 50, 70, and 90 steps, respectively. The largest lead over the next-best method occurs at 50 steps, where UniTra reaches 85.1\% compared with 82.0\% for SMWM. UniTra also outperforms LeWM on every task at all four reported budgets, with the largest gap on \emph{Cube}. At 50 steps, for example, UniTra succeeds in 80.0\% of trials on \emph{Cube}, compared with 65.9\% for LeWM.

The task-level results in Fig.~\ref{fig:latent_planning_budgets} show how performance changes with the interaction budget. On \emph{Reacher}, UniTra's success rate rises from 55.3\% at 30 steps to 96.7\% at 90 steps. On \emph{Cube}, it already reaches 79.6\% at 30 steps and changes little thereafter, reaching 80.1\% at 90 steps. UniTra ranks first on both tasks at all four budgets in Table~\ref{tab:Tab1}. On \emph{PushT}, SMWM leads at 30 steps, but UniTra improves from 77.9\% to 86.3\% between 30 and 50 steps and ranks first at 50, 70, and 90 steps. On \emph{TwoRoom}, SMWM and DINO-WM achieve higher success rates than UniTra throughout.

Taken together, these results show that UniTra's forward latent rollouts support goal-conditioned planning across the four tasks, with the highest average success rate under both the smallest and largest reported interaction budgets. Although UniTra uses all three dynamical formulations during training, planning uses only the forward formulation to evaluate candidate actions. Sec.~\ref{sec:ablation_studies} examines how training across formulations and adding cross-formulation consistency each contribute to this planning performance.

\subsection{Unified Representations}
\label{sec:unified_representations}

A unified representation should allow the same transition to be identified across the forward, inverse, and backward formulations, even though each formulation observes a different pair of transition components. We test this property through cross-formulation retrieval: given a query encoded under one formulation, we assess whether the matching transition ranks first among candidates encoded under another. To determine how cross-formulation consistency affects retrieval, we compare UniTra models trained with ($\lambda=1$) and without ($\lambda=0$) this objective.

On \emph{PushT}, we use 512 transitions from 128 held-out episodes, with four transitions per episode. For each transition, we extract a 192-dimensional query representation under each of the three formulations. We evaluate six retrieval directions $r \rightarrow r'$, where $r, r' \in \{\mathcal{F}, \mathcal{I}, \mathcal{B}\}$ and $r \neq r'$. In the \emph{Random-32} setting, each query under $r$ is compared with 32 candidates under $r'$. The candidate set contains the same transition as the query and 31 other transitions sampled uniformly from episodes other than the query episode. We rank the candidates by decreasing cosine similarity to the query and report Recall@1, the fraction of queries for which the matching transition ranks first.

Each pair of formulations shares one observed component: the initial state for $\mathcal{F}\leftrightarrow\mathcal{I}$, the resulting state for $\mathcal{I}\leftrightarrow\mathcal{B}$, and the action block for $\mathcal{F}\leftrightarrow\mathcal{B}$. The \emph{Hard-32} setting tests whether the matching transition can still be identified when candidates closely resemble the query in that shared component. For each query, we rank transitions from other episodes by distance to the query in the shared component and select the 31 nearest. These transitions and the matching transition form the candidate set.

Table~\ref{tab:cross_formulation_retrieval} shows that UniTra can retrieve the same transition across formulations, even when competing candidates closely resemble the query in the shared component. Adding cross-formulation consistency raises mean Recall@1 from 71.0\% to 98.3\% under \emph{Random-32} and from 51.4\% to 90.8\% under \emph{Hard-32}. Under \emph{Hard-32}, the gains are largest when the inverse representation serves as the query: Recall@1 increases by 75.4 percentage points for $\mathcal{I}\rightarrow\mathcal{F}$ and 71.0 points for $\mathcal{I}\rightarrow\mathcal{B}$. Recall@1 also increases by more than 43 percentage points in each reverse direction, and remains near 90\% for retrieval between the forward and backward formulations. These results support the claim that UniTra learns consistent representations of the same transition across all three formulations.

\begin{table}[t]
    \centering
    \small
    \setlength{\tabcolsep}{4pt}
    \caption{\textbf{Cross-formulation retrieval on \emph{PushT}.} Each query has 32 candidates: the matching transition and 31 distractors. \emph{Random-32} samples the distractors uniformly, whereas \emph{Hard-32} selects those closest to the query based on the component shared by the two formulations. Recall@1 (\%) is the percentage of queries for which the matching transition ranks first. We report mean Recall@1 across training runs with ($\lambda=1$) and without ($\lambda=0$) cross-formulation consistency. Bold indicates the higher mean within each row and candidate setting.}
    \label{tab:cross_formulation_retrieval}
    \begin{tabular}{@{}lcccc@{}}
        \toprule
        \multirow{2}{*}{Direction}
        & \multicolumn{2}{c}{Random-32}
        & \multicolumn{2}{c}{Hard-32} \\
        \cmidrule(lr){2-3}
        \cmidrule(lr){4-5}
        & $\lambda=0$ & $\lambda=1$
        & $\lambda=0$ & $\lambda=1$ \\
        \midrule
        $\mathcal{F}\rightarrow\mathcal{I}$
        & 73.6 & \textbf{96.9} & 42.4 & \textbf{87.7} \\
        $\mathcal{I}\rightarrow\mathcal{F}$
        & 37.7 & \textbf{99.6} & 19.3 & \textbf{94.7} \\
        $\mathcal{F}\rightarrow\mathcal{B}$
        & 97.3 & \textbf{98.5} & 89.3 & \textbf{90.6} \\
        $\mathcal{B}\rightarrow\mathcal{F}$
        & 96.7 & \textbf{98.6} & \textbf{90.2} & 89.9 \\
        $\mathcal{I}\rightarrow\mathcal{B}$
        & 43.0 & \textbf{99.7} & 22.9 & \textbf{93.9} \\
        $\mathcal{B}\rightarrow\mathcal{I}$
        & 77.5 & \textbf{96.6} & 44.5 & \textbf{87.8} \\
        \midrule
        Mean & 71.0 & \textbf{98.3} & 51.4 & \textbf{90.8} \\
        \bottomrule
    \end{tabular}
\end{table}

\subsection{Shared Dynamical Structure}
\label{sec:shared_dynamical_structure}

Having examined whether representations of the same transition can be matched across formulations, we now ask whether they encode dynamical information in a form that supports a common readout. For each of the forward, inverse, and backward formulations, we fit a linear readout to predict block displacement, and apply it without refitting to representations from the other two formulations. We compare UniTra models trained with ($\lambda=1$) and without ($\lambda=0$) cross-formulation consistency to assess how this objective affects common readout.

On \emph{PushT}, the readout target is the planar block displacement $\Delta\mathbf{p}=\mathbf{p}_{t+1}-\mathbf{p}_t$ over the final transition in a three-transition window. This transition spans five control steps, and $\mathbf{p}_t\in\mathbb{R}^2$ denotes the planar position of the T-shaped block. We use one clip per episode, with 1,024 training clips for fitting and 512 validation clips for evaluation. For each frozen world model, we fit a separate ridge readout to the query representations from each source formulation. We select the regularization strength using only the fitting partition, then refit the readout on all 1,024 training clips. We evaluate each readout on all three formulations, keeping the source formulation's feature centering, single global RMS scale, displacement standardization, and readout weights fixed.

To quantify how readout error changes across formulations, we compare each readout's performance on its source formulation with its performance on the other two formulations. Let $E_{r\rightarrow r'}$ denote the validation MSE on standardized displacement targets when a readout fitted on formulation $r$ is evaluated on formulation $r'$. The \emph{Within} error averages the three source-formulation errors ($r=r'$), and the \emph{Transfer} error averages the errors across all transfer directions ($r\ne r'$). We define the transfer gap as
\begin{equation}
    \operatorname{Gap}
    = \frac{1}{6}\sum_{r\ne r'} E_{r\rightarrow r'}
    - \frac{1}{3}\sum_r E_{r\rightarrow r}.
\end{equation}
Using the same fitted readouts, we report these metrics for all evaluation transitions (\emph{All}) and for the subset in which the block's displacement exceeds one workspace unit (\emph{Moving}, $\|\Delta\mathbf{p}\|_2>1$). On the \emph{Moving} subset, we also report $R^2$ to measure how much of the variation in block displacement the transferred readouts explain.

Table~\ref{tab:cross_formulation_transfer} shows that a linear readout fitted on one formulation can recover block displacement from the other two without refitting. On the \emph{Moving} subset, UniTra with cross-formulation consistency achieves a mean transfer $R^2$ of $0.388$, with a positive mean $R^2$ in each of the six transfer directions. Without consistency, mean transfer $R^2$ falls to $-0.257$. On the full evaluation set, adding consistency reduces transfer MSE from $2.751$ to $0.948$, while within-formulation MSE changes only slightly, from $0.458$ to $0.412$. The transfer gap narrows by approximately $77\%$ overall and $68\%$ on moving transitions. These results support the claim that UniTra's forward, inverse, and backward representations encode a shared aspect of transition dynamics in a form accessible to the same linear readout.

\begin{table}[t]
    \centering
    \small
    \setlength{\tabcolsep}{3pt}
    \caption{\textbf{Cross-formulation transfer of linear readouts for block displacement on \emph{PushT}.} Each readout is fitted on one formulation and applied unchanged to all three. \emph{Within} and \emph{Transfer} report mean MSE on displacements across the three within-formulation evaluations and the six cross-formulation directions, respectively. \emph{Gap} is \emph{Transfer} minus \emph{Within}. \emph{All} includes all evaluation transitions, and \emph{Moving} includes those with $\|\Delta\mathbf{p}\|_2>1$ in workspace units. Values are means across three training runs per setting, with ($\lambda=1$) or without ($\lambda=0$) cross-formulation consistency. For \emph{Gap}, $\pm$ denotes the sample standard deviation. Bold marks the lower mean for each metric within each subset.}
    \label{tab:cross_formulation_transfer}
    \begin{tabular}{@{}lcccc@{}}
        \toprule
        Subset & $\lambda$ & Within & Transfer & Gap $\downarrow$ \\
        \midrule
        \multirow{2}{*}{All}
        & 0 & 0.458 & 2.751 & 2.293 \(\pm\) 0.677 \\
        & 1
        & \textbf{0.412}
        & \textbf{0.948}
        & \textbf{0.537 \(\pm\) 0.004} \\
        \midrule
        \multirow{2}{*}{Moving}
        & 0 & 0.712 & 2.441 & 1.729 \(\pm\) 0.352 \\
        & 1
        & \textbf{0.629}
        & \textbf{1.189}
        & \textbf{0.559 \(\pm\) 0.018} \\
        \bottomrule
    \end{tabular}
\end{table}

\subsection{Goal-Conditioned Action Selection}
\label{sec:goal_conditioned_action_selection}

\begin{table*}[!b]
    \centering
    \caption{\textbf{Goal-conditioned action selection on \emph{PushT}.} Candidates are selected using either predicted endpoint embeddings or embeddings of their executed final images. Selected $\mathcal{G}$ is the physical goal distance of the chosen sequence, and regret $R$ is its excess distance over the best of the 32 candidates from the same starting state. The minimum $\mathcal{G}$ averaged over starting states is $3.7230$. Values are mean $\pm$ standard deviation across three training runs. Lower values are better.}
    \label{tab:physical_fidelity}
    \begin{tabular}{@{}lcccc@{}}
        \toprule
        & \multicolumn{2}{c}{Predicted endpoint}
        & \multicolumn{2}{c}{Executed image} \\
        \cmidrule(lr){2-3}\cmidrule(l){4-5}
        Method & Selected $\mathcal{G}\downarrow$ & Regret $R\downarrow$
               & Selected $\mathcal{G}\downarrow$ & Regret $R\downarrow$ \\
        \midrule
        LeWM   & $5.0903 \pm 0.1481$ & $1.3673 \pm 0.1481$
               & $5.1735 \pm 0.0960$ & $1.4506 \pm 0.0960$ \\
        UniTra & $\mathbf{4.6288 \pm 0.1078}$ & $\mathbf{0.9059 \pm 0.1078}$
               & $\mathbf{4.8953 \pm 0.1189}$ & $\mathbf{1.1724 \pm 0.1189}$ \\
        \bottomrule
    \end{tabular}
\end{table*}

In goal-conditioned planning (Sec.~\ref{sec:planning_performance}), each model ranks candidate action sequences by the distance between their predicted endpoint embeddings and the goal embedding~\cite{lewm,dalewm,ngc}. We examine whether this criterion selects sequences that end close to the goal in physical space on \emph{PushT}. We randomly sample 64 starting states from distinct trajectories and pair each with the goal observation recorded 25 low-level control steps later in the same trajectory. For each starting state, UniTra and LeWM evaluate the same 32 candidate action sequences, each spanning 25 low-level control steps.

We compare two conditions that differ only in how the endpoint embedding is obtained. In the \emph{predicted endpoint} condition, each model rolls out each candidate sequence to predict its endpoint embedding. In the \emph{executed image} condition, we execute all 32 sequences from the same starting state in the simulator and record their final images and physical states. Each model then uses its observation encoder to encode the same final images. In both conditions, each model encodes the goal observation with its own observation encoder and selects the sequence whose endpoint embedding has the smallest squared Euclidean distance to its goal embedding, using the same ranking criterion as in CEM elite selection~\cite{lewm}. The first condition evaluates action selection using model rollouts. The second examines whether distances between observation embeddings can guide the same choice when the endpoints are observed directly.

We evaluate the selected sequences using the recorded physical states. For each candidate, let $d_{\mathrm{pos}}$ denote the Euclidean norm of the concatenated planar position errors of the agent and the block relative to their goal positions, and let $d_{\mathrm{ang}}$ denote the absolute shortest angular difference between the block's final and goal orientations modulo $2\pi$. We define the physical goal distance as the larger of the two normalized errors,
\begin{equation}
    \mathcal{G} = \max\left(\frac{d_{\mathrm{pos}}}{20}, \frac{d_{\mathrm{ang}}}{\pi/9}\right).
\end{equation}
A smaller $\mathcal{G}$ indicates that the sequence ends closer to the goal. To measure how well each model selects among the candidates available from a given starting state, we compute the selection regret
\begin{equation}
    R = \mathcal{G}_{\mathrm{selected}} - \min_{1 \leq j \leq 32} \mathcal{G}_j,
\end{equation}
where $\mathcal{G}_{\mathrm{selected}}$ is the physical goal distance of the sequence selected by latent distance and $\mathcal{G}_j$ is that of candidate $j$. A regret of zero means that the selected sequence attains the smallest physical goal distance in the candidate set.

Table~\ref{tab:physical_fidelity} shows that, when selection uses predicted endpoints, the sequences chosen by UniTra end closer to the goal on average than those chosen by LeWM. The mean physical goal distance is 4.6288 for UniTra and 5.0903 for LeWM. Relative to the best candidate available from each starting state, this reduces mean regret from 1.3673 to 0.9059. When both models score the same executed final images, UniTra again selects sequences with a lower mean physical goal distance (4.8953 vs.\ 5.1735) and lower mean regret (1.1724 vs.\ 1.4506). This comparison shows that UniTra's advantage persists when selection uses only the encoded endpoint and goal observations. On \emph{PushT}, distance to the goal embedding therefore guides UniTra toward physically closer endpoints both when it predicts the outcomes of candidate actions and when it observes those outcomes directly.

\subsection{Ablation Studies}
\label{sec:ablation_studies}

\begin{table}[!htbp]
    \centering
    \caption{\textbf{Ablation study on \emph{Reacher} and \emph{Cube}.} We report mean planning success rates (\%) at an interaction budget of 50 low-level control steps. UniTra variants differ in the formulations used for masked-transition prediction and the weight $\lambda$ of cross-formulation consistency. The full UniTra model uses all three formulations with $\lambda=1$. The highest success rate for each task is shown in bold.}
    \label{tab:ablation}
    \setlength{\tabcolsep}{4pt}
    \resizebox{\linewidth}{!}{\begin{tabular}{@{}lccc@{}}
        \toprule
        Prediction formulations & Consistency ($\lambda$) & Reacher & Cube \\
        \midrule
        LeWM
            & N/A & 80.1 & 65.9 \\
        \midrule
        Forward only
            & 0 & 80.4 & 73.6 \\
        Forward, inverse, backward
            & 0 & 81.2 & 77.6 \\
        Forward, inverse, backward
            & 1 & \textbf{81.7} & \textbf{80.0} \\
        \bottomrule
    \end{tabular}}
\end{table}

We examine how masked-transition prediction across dynamical formulations and cross-formulation consistency contribute to latent planning on \emph{Reacher} and \emph{Cube}. We first compare forward-only prediction with masked-transition prediction across the forward, inverse, and backward formulations, setting $\lambda=0$ in both cases. We then retain all three formulations and set $\lambda=1$ to assess the additional contribution of cross-formulation consistency. We evaluate all variants using the planning protocol described in Sec.~\ref{sec:planning_performance} and include LeWM for reference.

Table~\ref{tab:ablation} shows that adding the inverse and backward formulations increases the planning success rate from 80.4\% to 81.2\% on \emph{Reacher} and from 73.6\% to 77.6\% on \emph{Cube}. Adding cross-formulation consistency yields further gains of 0.5 and 2.4 percentage points, respectively. These results show that training across all three formulations improves planning success on both tasks even without cross-formulation consistency, and that adding consistency further improves the full model. Both contributions are more pronounced on \emph{Cube}, where together they raise the success rate by 6.4 percentage points over forward-only prediction, and 14.1 percentage points over LeWM.

\section{Conclusion}

UniTra takes a transition-centric view of world modeling: the object to be learned is the relationship among an initial state, an action, and a resulting state, while the direction of inference depends on what is observed. By aligning different views of the same transition while retaining the information needed for each dynamics readout, UniTra learns representations that support forward prediction, inverse action inference, and backward state inference. Experiments provide evidence for shared dynamical structure across these formulations, reflected in a common encoding of physical changes between the two states, and demonstrate the utility of this structure for goal-conditioned planning through the forward readout. More broadly, this work suggests that a world model's knowledge of an environment can be assessed by how consistently it can reason about the same interaction as the available evidence changes. Future prediction is one expression of that knowledge.

\section*{LLM Usage Statement}

ChatGPT was used solely to assist with language polishing and improving the clarity and readability of the manuscript. All research ideas, methodological designs, experimental procedures, results, and scientific conclusions were developed and verified by the authors, who take full responsibility for the content of the paper.
{
    \small
    \bibliographystyle{ieeenat_fullname}
    \bibliography{main}

@String(CVPR= {IEEE Conf. Comput. Vis. Pattern Recog.})

@String(ICCV= {Int. Conf. Comput. Vis.})

@String(ECCV= {Eur. Conf. Comput. Vis.})

@String(NIPS= {Adv. Neural Inform. Process. Syst.})

@String(ICLR = {Int. Conf. Learn. Represent.})

@article{acmtm,
  title = {No Gaussian Required: Contrastive Inverse Dynamics for {JEPA} World Models},
  author = {Boylan, Jack and Hokamp, Chris},
  journal = {arXiv preprint arXiv:2608.17542},
  year = {2026},
  url = {https://arxiv.org/abs/2608.17542}
}

@inproceedings{adamw,
  title = {Decoupled Weight Decay Regularization},
  author = {Loshchilov, Ilya and Hutter, Frank},
  booktitle = ICLR,
  year = {2019},
  url = {https://openreview.net/forum?id=Bkg6RiCqY7}
}

@inproceedings{batchnorm,
  title = {Batch Normalization: Accelerating Deep Network Training by Reducing Internal Covariate Shift},
  author = {Ioffe, Sergey and Szegedy, Christian},
  booktitle = {Proceedings of the 32nd International Conference on Machine Learning},
  series = {Proceedings of Machine Learning Research},
  volume = {37},
  pages = {448--456},
  year = {2015},
  publisher = {PMLR},
  url = {https://proceedings.mlr.press/v37/ioffe15.html}
}

@inproceedings{bmpo,
  title = {Bidirectional Model-based Policy Optimization},
  author = {Lai, Hang and Shen, Jian and Zhang, Weinan and Yu, Yong},
  booktitle = {Proceedings of the 37th International Conference on Machine Learning},
  series = {Proceedings of Machine Learning Research},
  volume = {119},
  pages = {5618--5627},
  publisher = {PMLR},
  year = {2020},
  url = {https://proceedings.mlr.press/v119/lai20b.html}
}

@inproceedings{bt,
  title = {{Barlow Twins}: Self-Supervised Learning via Redundancy Reduction},
  author = {Zbontar, Jure and Jing, Li and Misra, Ishan and
            LeCun, Yann and Deny, Stephane},
  booktitle = {Proceedings of the 38th International Conference on Machine Learning},
  series = {Proceedings of Machine Learning Research},
  volume = {139},
  pages = {12310--12320},
  year = {2021},
  publisher = {PMLR},
  url = {https://proceedings.mlr.press/v139/zbontar21a.html}
}

@inproceedings{byol,
  title = {Bootstrap Your Own Latent: A New Approach to Self-Supervised Learning},
  author = {Grill, Jean-Bastien and Strub, Florian and Altch{\'e}, Florent and
            Tallec, Corentin and Richemond, Pierre and Buchatskaya, Elena and
            Doersch, Carl and Avila Pires, Bernardo and Guo, Zhaohan and
            Gheshlaghi Azar, Mohammad and Piot, Bilal and Kavukcuoglu, Koray and
            Munos, Remi and Valko, Michal},
  booktitle = NIPS,
  volume = {33},
  pages = {21271--21284},
  year = {2020},
  url = {https://proceedings.neurips.cc/paper_files/paper/2020/hash/f3ada80d5c4ee70142b17b8192b2958e-Abstract.html}
}

@inproceedings{cadm,
  title = {Context-aware Dynamics Model for Generalization in Model-Based Reinforcement Learning},
  author = {Lee, Kimin and Seo, Younggyo and Lee, Seunghyun and
            Lee, Honglak and Shin, Jinwoo},
  booktitle = {Proceedings of the 37th International Conference on Machine Learning},
  series = {Proceedings of Machine Learning Research},
  volume = {119},
  pages = {5757--5766},
  publisher = {PMLR},
  year = {2020},
  url = {https://proceedings.mlr.press/v119/lee20g.html}
}

@article{cem,
  title = {A Tutorial on the Cross-Entropy Method},
  author = {de Boer, Pieter-Tjerk and Kroese, Dirk P. and
            Mannor, Shie and Rubinstein, Reuven Y.},
  journal = {Annals of Operations Research},
  volume = {134},
  pages = {19--67},
  year = {2005},
  doi = {10.1007/s10479-005-5724-z}
}

@inproceedings{diffusionpolicy,
  title = {Diffusion Policy: Visuomotor Policy Learning via Action Diffusion},
  author = {Chi, Cheng and Feng, Siyuan and Du, Yilun and Xu, Zhenjia and
            Cousineau, Eric and Burchfiel, Benjamin and Song, Shuran},
  booktitle = {Proceedings of Robotics: Science and Systems},
  year = {2023},
  doi = {10.15607/RSS.2023.XIX.026},
  url = {https://www.roboticsproceedings.org/rss19/p026.html}
}

@inproceedings{dino,
  title = {Emerging Properties in Self-Supervised Vision Transformers},
  author = {Caron, Mathilde and Touvron, Hugo and Misra, Ishan and
            J{\'e}gou, Herv{\'e} and Mairal, Julien and
            Bojanowski, Piotr and Joulin, Armand},
  booktitle = ICCV,
  pages = {9650--9660},
  year = {2021},
  url = {https://arxiv.org/abs/2104.14294}
}

@article{dinov2,
  title = {{DINOv2}: Learning Robust Visual Features without Supervision},
  author = {Oquab, Maxime and Darcet, Timoth{\'e}e and Moutakanni, Th{\'e}o and
            Vo, Huy V. and Szafraniec, Marc and Khalidov, Vasil and
            Fernandez, Pierre and Haziza, Daniel and Massa, Francisco and
            El-Nouby, Alaaeldin and Assran, Mahmoud and Ballas, Nicolas and
            Galuba, Wojciech and Howes, Russell and Huang, Po-Yao and
            Li, Shang-Wen and Misra, Ishan and Rabbat, Michael and
            Sharma, Vasu and Synnaeve, Gabriel and Xu, Hu and
            J{\'e}gou, Herv{\'e} and Mairal, Julien and Labatut, Patrick and
            Joulin, Armand and Bojanowski, Piotr},
  journal = {Transactions on Machine Learning Research},
  year = {2024},
  url = {https://openreview.net/forum?id=a68SUt6zFt}
}

@inproceedings{dinowm,
  title = {{DINO}-{WM}: World Models on Pre-trained Visual Features enable Zero-shot Planning},
  author = {Zhou, Gaoyue and Pan, Hengkai and LeCun, Yann and Pinto, Lerrel},
  booktitle = {Proceedings of the 42nd International Conference on Machine Learning},
  series = {Proceedings of Machine Learning Research},
  volume = {267},
  pages = {79115--79135},
  publisher = {PMLR},
  year = {2025},
  url = {https://proceedings.mlr.press/v267/zhou25t.html}
}

@inproceedings{dit,
  title = {Scalable Diffusion Models with Transformers},
  author = {Peebles, William and Xie, Saining},
  booktitle = ICCV,
  pages = {4195--4205},
  year = {2023},
  url = {https://openaccess.thecvf.com/content/ICCV2023/html/Peebles_Scalable_Diffusion_Models_with_Transformers_ICCV_2023_paper.html}
}

@article{dmcontrol,
  title = {{DeepMind Control Suite}},
  author = {Tassa, Yuval and Doron, Yotam and Muldal, Alistair and Erez, Tom and
            Li, Yazhe and de Las Casas, Diego and Budden, David and
            Abdolmaleki, Abbas and Merel, Josh and Lefrancq, Andrew and
            Lillicrap, Timothy and Riedmiller, Martin},
  journal = {arXiv preprint arXiv:1801.00690},
  year = {2018},
  url = {https://arxiv.org/abs/1801.00690}
}

@inproceedings{dreamer,
  title = {Dream to Control: Learning Behaviors by Latent Imagination},
  author = {Hafner, Danijar and Lillicrap, Timothy and Ba, Jimmy and Norouzi, Mohammad},
  booktitle = ICLR,
  year = {2020},
  url = {https://arxiv.org/abs/1912.01603}
}

@inproceedings{groupnorm,
  title = {Group Normalization},
  author = {Wu, Yuxin and He, Kaiming},
  booktitle = ECCV,
  pages = {3--19},
  year = {2018},
  url = {https://openaccess.thecvf.com/content_ECCV_2018/html/Yuxin_Wu_Group_Normalization_ECCV_2018_paper.html}
}

@inproceedings{ibot,
  title = {{iBOT}: Image {BERT} Pre-Training with Online Tokenizer},
  author = {Zhou, Jinghao and Wei, Chen and Wang, Huiyu and
            Shen, Wei and Xie, Cihang and Yuille, Alan and Kong, Tao},
  booktitle = ICLR,
  year = {2022},
  url = {https://arxiv.org/abs/2111.07832}
}

@inproceedings{idpretraining,
  title = {Inverse Dynamics Pretraining Learns Good Representations for Multitask Imitation},
  author = {Brandfonbrener, David and Nachum, Ofir and Bruna, Joan},
  booktitle = NIPS,
  volume = {36},
  pages = {66953--66978},
  year = {2023},
  doi = {10.52202/075280-2925},
  url = {https://proceedings.neurips.cc/paper_files/paper/2023/hash/d36dfcdb14473a8526111c221660f2ab-Abstract-Conference.html}
}

@article{layernorm,
  title = {Layer Normalization},
  author = {Ba, Jimmy Lei and Kiros, Jamie Ryan and Hinton, Geoffrey E.},
  journal = {arXiv preprint arXiv:1607.06450},
  year = {2016},
  url = {https://arxiv.org/abs/1607.06450}
}

@article{lejepa,
  title = {{LeJEPA}: Provable and Scalable Self-Supervised Learning Without the Heuristics},
  author = {Balestriero, Randall and LeCun, Yann},
  journal = {arXiv preprint arXiv:2511.08544},
  year = {2025},
  url = {https://arxiv.org/abs/2511.08544}
}

@article{lewam,
  title = {Diffusion-Steering-Based {MPC} with a {JEPA} World Action Model},
  author = {Hegde, Shashank and Popov, Alexander and Aljalbout, Elie and Smolyanskiy, Nikolai},
  journal = {arXiv preprint arXiv:2610.12407},
  year = {2026},
  url = {https://arxiv.org/abs/2610.12407v2}
}

@inproceedings{lewm,
  title = {{LeWorldModel}: Stable End-to-End Joint-Embedding Predictive Architecture from Pixels},
  author = {Maes, Lucas and Le Lidec, Quentin and Scieur, Damien and
            LeCun, Yann and Balestriero, Randall},
  booktitle = NIPS,
  year = {2026},
  note = {To appear},
  url = {https://neurips.cc/virtual/2026/poster/150076}
}

@inproceedings{mae,
  title = {Masked Autoencoders Are Scalable Vision Learners},
  author = {He, Kaiming and Chen, Xinlei and Xie, Saining and
            Li, Yanghao and Doll{\'a}r, Piotr and Girshick, Ross},
  booktitle = CVPR,
  pages = {16000--16009},
  year = {2022},
  url = {https://openaccess.thecvf.com/content/CVPR2022/html/He_Masked_Autoencoders_Are_Scalable_Vision_Learners_CVPR_2022_paper.html}
}

@inproceedings{maskdp,
  title = {Masked Autoencoding for Scalable and Generalizable Decision Making},
  author = {Liu, Fangchen and Liu, Hao and Grover, Aditya and Abbeel, Pieter},
  booktitle = NIPS,
  volume = {35},
  pages = {12608--12618},
  year = {2022},
  doi = {10.52202/068431-0916},
  url = {https://papers.neurips.cc/paper_files/paper/2022/hash/51fda94414996902ddaaa35561b97294-Abstract-Conference.html}
}

@inproceedings{mtm,
  title = {Masked Trajectory Models for Prediction, Representation, and Control},
  author = {Wu, Philipp and Majumdar, Arjun and Stone, Kevin and
            Lin, Yixin and Mordatch, Igor and Abbeel, Pieter and
            Rajeswaran, Aravind},
  booktitle = {Proceedings of the 40th International Conference on Machine Learning},
  series = {Proceedings of Machine Learning Research},
  volume = {202},
  pages = {37607--37623},
  publisher = {PMLR},
  year = {2023},
  url = {https://proceedings.mlr.press/v202/wu23o.html}
}

@inproceedings{mujoco,
  title = {{MuJoCo}: A Physics Engine for Model-Based Control},
  author = {Todorov, Emanuel and Erez, Tom and Tassa, Yuval},
  booktitle = {2012 IEEE/RSJ International Conference on Intelligent Robots and Systems},
  pages = {5026--5033},
  year = {2012},
  publisher = {IEEE},
  doi = {10.1109/IROS.2012.6386109},
  url = {https://ieeexplore.ieee.org/document/6386109/}
}

@inproceedings{mwm,
  title = {Masked World Models for Visual Control},
  author = {Seo, Younggyo and Hafner, Danijar and Liu, Hao and Liu, Fangchen and
            James, Stephen and Lee, Kimin and Abbeel, Pieter},
  booktitle = {Proceedings of The 6th Conference on Robot Learning},
  series = {Proceedings of Machine Learning Research},
  volume = {205},
  pages = {1332--1344},
  publisher = {PMLR},
  year = {2023},
  url = {https://proceedings.mlr.press/v205/seo23a.html}
}

@inproceedings{ogbench,
  title = {{OGBench}: Benchmarking Offline Goal-Conditioned {RL}},
  author = {Park, Seohong and Frans, Kevin and Eysenbach, Benjamin and Levine, Sergey},
  booktitle = ICLR,
  year = {2025},
  url = {https://proceedings.iclr.cc/paper_files/paper/2025/hash/ecd92623ac899357312aaa8915853699-Abstract-Conference.html}
}

@inproceedings{planet,
  title = {Learning Latent Dynamics for Planning from Pixels},
  author = {Hafner, Danijar and Lillicrap, Timothy P. and Fischer, Ian and
            Villegas, Ruben and Ha, David and Lee, Honglak and Davidson, James},
  booktitle = {Proceedings of the 36th International Conference on Machine Learning},
  series = {Proceedings of Machine Learning Research},
  volume = {97},
  pages = {2555--2565},
  publisher = {PMLR},
  year = {2019},
  url = {https://proceedings.mlr.press/v97/hafner19a.html}
}

@inproceedings{playvirtual,
  title = {{PlayVirtual}: Augmenting Cycle-Consistent Virtual Trajectories for Reinforcement Learning},
  author = {Yu, Tao and Lan, Cuiling and Zeng, Wenjun and Feng, Mingxiao and
            Zhang, Zhizheng and Chen, Zhibo},
  booktitle = NIPS,
  volume = {34},
  year = {2021},
  url = {https://papers.nips.cc/paper_files/paper/2021/hash/2a38a4a9316c49e5a833517c45d31070-Abstract.html}
}

@inproceedings{pldm,
  title = {Learning from Reward-Free Offline Data: A Case for Planning with Latent Dynamics Models},
  author = {Sobal, Uladzislau and Zhang, Wancong and Cho, Kyunghyun and
            Balestriero, Randall and Rudner, Tim G. J. and LeCun, Yann},
  booktitle = NIPS,
  volume = {38},
  pages = {43905--43941},
  year = {2025},
  doi = {10.52202/085713-1465},
  url = {https://proceedings.neurips.cc/paper_files/paper/2025/hash/3e7cf447f21cd11c846463affefce665-Abstract-Conference.html}
}

@inproceedings{r3m,
  title = {{R3M}: A Universal Visual Representation for Robot Manipulation},
  author = {Nair, Suraj and Rajeswaran, Aravind and Kumar, Vikash and
            Finn, Chelsea and Gupta, Abhinav},
  booktitle = {Proceedings of The 6th Conference on Robot Learning},
  series = {Proceedings of Machine Learning Research},
  volume = {205},
  pages = {892--909},
  year = {2023},
  publisher = {PMLR},
  url = {https://proceedings.mlr.press/v205/nair23a.html}
}

@article{ridgeregression,
  title = {Ridge Regression: Biased Estimation for Nonorthogonal Problems},
  author = {Hoerl, Arthur E. and Kennard, Robert W.},
  journal = {Technometrics},
  volume = {12},
  number = {1},
  pages = {55--67},
  year = {1970},
  doi = {10.1080/00401706.1970.10488634},
  url = {https://www.tandfonline.com/doi/abs/10.1080/00401706.1970.10488634}
}

@inproceedings{simsiam,
  title = {Exploring Simple Siamese Representation Learning},
  author = {Chen, Xinlei and He, Kaiming},
  booktitle = CVPR,
  pages = {15745--15753},
  year = {2021}
}

@inproceedings{smart,
  title = {{SMART}: Self-supervised Multi-task pretrAining with contRol Transformers},
  author = {Sun, Yanchao and Ma, Shuang and Madaan, Ratnesh and
            Bonatti, Rogerio and Huang, Furong and Kapoor, Ashish},
  booktitle = ICLR,
  year = {2023},
  url = {https://openreview.net/forum?id=9piH3Hg8QEf}
}

@article{smwm,
  title = {Sensorimotor World Models: Perception for Action via Inverse Dynamics},
  author = {Ivashkov, Petr and Balestriero, Randall and Sch{\"o}lkopf, Bernhard},
  journal = {arXiv preprint arXiv:2606.20104v1},
  year = {2026},
  url = {https://arxiv.org/abs/2606.20104v1}
}

@misc{swm,
  title = {stable-worldmodel-v1: Reproducible World Modeling Research and Evaluation},
  author = {Maes, Lucas and Le Lidec, Quentin and Haramati, Dan and
            Massaudi, Nassim and Scieur, Damien and LeCun, Yann and
            Balestriero, Randall},
  year = {2026},
  eprint = {2602.08968},
  archivePrefix = {arXiv},
  primaryClass = {cs.AI},
  url = {https://arxiv.org/abs/2602.08968}
}

@inproceedings{tdmpc,
  title = {Temporal Difference Learning for Model Predictive Control},
  author = {Hansen, Nicklas A and Su, Hao and Wang, Xiaolong},
  booktitle = {Proceedings of the 39th International Conference on Machine Learning},
  series = {Proceedings of Machine Learning Research},
  volume = {162},
  pages = {8387--8406},
  publisher = {PMLR},
  year = {2022},
  url = {https://proceedings.mlr.press/v162/hansen22a.html}
}

@inproceedings{transformer,
  title = {Attention Is All You Need},
  author = {Vaswani, Ashish and Shazeer, Noam and Parmar, Niki and
            Uszkoreit, Jakob and Jones, Llion and Gomez, Aidan N. and
            Kaiser, Lukasz and Polosukhin, Illia},
  booktitle = NIPS,
  volume = {30},
  pages = {5998--6008},
  year = {2017},
  url = {https://proceedings.neurips.cc/paper_files/paper/2017/hash/3f5ee243547dee91fbd053c1c4a845aa-Abstract.html}
}

@article{unstable,
  title = {Preserving Unstable Modes Through Inverse Dynamics in {JEPA} World Models},
  author = {Toso, Leonardo F. and LeCun, Yann and Anderson, James and Bounou, Oumayma},
  journal = {arXiv preprint arXiv:2610.07540},
  year = {2026},
  url = {https://arxiv.org/abs/2610.07540}
}

@inproceedings{vicreg,
  title = {{VICReg}: Variance-Invariance-Covariance Regularization for Self-Supervised Learning},
  author = {Bardes, Adrien and Ponce, Jean and LeCun, Yann},
  booktitle = ICLR,
  year = {2022},
  url = {https://openreview.net/forum?id=xm6YD62D1Ub}
}

@inproceedings{videomae,
  title = {{VideoMAE}: Masked Autoencoders Are Data-Efficient Learners for Self-Supervised Video Pre-Training},
  author = {Tong, Zhan and Song, Yibing and Wang, Jue and Wang, Limin},
  booktitle = NIPS,
  volume = {35},
  pages = {10078--10093},
  year = {2022}
}

@article{wam,
  title = {Enhancing Policy Learning with World-Action Model},
  author = {Han, Yuci and Yilmaz, Alper},
  journal = {arXiv preprint arXiv:2603.28955},
  year = {2026},
  url = {https://arxiv.org/abs/2603.28955}
}

@inproceedings{worldmodels,
  title = {Recurrent World Models Facilitate Policy Evolution},
  author = {Ha, David and Schmidhuber, J{\"u}rgen},
  booktitle = NIPS,
  volume = {31},
  pages = {2451--2463},
  year = {2018},
  url = {https://papers.nips.cc/paper_files/paper/2018/hash/2de5d16682c3c35007e4e92982f1a2ba-Abstract.html}
}

@article{vjepa2,
  title = {{V-JEPA 2}: Self-Supervised Video Models Enable Understanding, Prediction and Planning},
  author = {Assran, Mahmoud and Bardes, Adrien and Fan, David and
            Garrido, Quentin and Howes, Russell and Komeili, Mojtaba and
            Muckley, Matthew and Rizvi, Ammar and Roberts, Claire and
            Sinha, Koustuv and Zholus, Artem and Arnaud, Sergio and
            Gejji, Abha and Martin, Ada and Robert Hogan, Francois and
            Dugas, Daniel and Bojanowski, Piotr and Khalidov, Vasil and
            Labatut, Patrick and Massa, Francisco and Szafraniec, Marc and
            Krishnakumar, Kapil and Li, Yong and Ma, Xiaodong and
            Chandar, Sarath and Meier, Franziska and LeCun, Yann and
            Rabbat, Michael and Ballas, Nicolas},
  journal = {arXiv preprint arXiv:2506.09985},
  year = {2025},
  url = {https://arxiv.org/abs/2506.09985}
}

@inproceedings{poke,
  title = {Learning to Poke by Poking: Experiential Learning of Intuitive Physics},
  author = {Agrawal, Pulkit and Nair, Ashvin V. and Abbeel, Pieter and
            Malik, Jitendra and Levine, Sergey},
  booktitle = NIPS,
  volume = {29},
  pages = {5074--5082},
  year = {2016}
}

@inproceedings{icm,
  title = {Curiosity-Driven Exploration by Self-Supervised Prediction},
  author = {Pathak, Deepak and Agrawal, Pulkit and
            Efros, Alexei A. and Darrell, Trevor},
  booktitle = {International Conference on Machine Learning},
  volume = {70},
  pages = {2778--2787},
  year = {2017},
  url = {https://proceedings.mlr.press/v70/pathak17a.html}
}

@inproceedings{cloud,
  title = {{CLOUD}: Contrastive Learning of Unsupervised Dynamics},
  author = {Wang, Jianren and Lu, Yujie and Zhao, Hang},
  booktitle = {Proceedings of the 2020 Conference on Robot Learning},
  volume = {155},
  pages = {365--376},
  year = {2021},
  url = {https://proceedings.mlr.press/v155/wang21c.html}
}

@article{bit,
  title = {Learning Robust Representations via Bidirectional Transition for Visual Reinforcement Learning},
  author = {Hu, Xiaobo and Lin, Youfang and Wang, Jinwen and
            Liu, Yue and Wang, Shuo and Fan, Hehe and Lv, Kai},
  journal = {ACM Transactions on Multimedia Computing, Communications, and Applications},
  volume = {21},
  number = {10},
  year = {2025},
  doi = {10.1145/3765517}
}

@article{sigmalewm,
  title = {{$\Sigma$-LeWM}: Learning World Models via {S}-Information for Robot Control},
  author = {Zu, Xinrui and Przystupa, Michael and Yang, Zhao and
            Yu, Shujian and Luck, Kevin Sebastian},
  journal = {arXiv preprint arXiv:2611.12732},
  year = {2026},
  url = {https://arxiv.org/abs/2611.12732}
}

@inproceedings{ijepa,
  title = {Self-Supervised Learning from Images with a Joint-Embedding Predictive Architecture},
  author = {Assran, Mahmoud and Duval, Quentin and Misra, Ishan and
            Bojanowski, Piotr and Vincent, Pascal and Rabbat, Michael and
            LeCun, Yann and Ballas, Nicolas},
  booktitle = CVPR,
  year = {2023},
  doi = {10.1109/CVPR52729.2023.01499}
}

@inproceedings{unimask,
  title = {{Uni[MASK]}: Unified Inference in Sequential Decision Problems},
  author = {Carroll, Micah and Paradise, Orr and Lin, Jessy and
            Georgescu, Raluca and Sun, Mingfei and Bignell, David and
            Milani, Stephanie and Hofmann, Katja and Hausknecht, Matthew and
            Dragan, Anca and Devlin, Sam},
  booktitle = NIPS,
  volume = {35},
  pages = {35365--35378},
  year = {2022}
}

@inproceedings{spr,
  title = {Data-Efficient Reinforcement Learning with Self-Predictive Representations},
  author = {Schwarzer, Max and Anand, Ankesh and Goel, Rishab and
            Hjelm, R. Devon and Courville, Aaron and Bachman, Philip},
  booktitle = ICLR,
  year = {2021},
  url = {https://arxiv.org/abs/2007.05929}
}

@article{vcd,
  title = {Accelerating Representation Learning with View-Consistent Dynamics in Data-Efficient Reinforcement Learning},
  author = {Huang, Tao and Wang, Jiachen and Chen, Xiao},
  journal = {arXiv preprint arXiv:2201.07016},
  year = {2022},
  url = {https://arxiv.org/abs/2201.07016}
}

@article{dalewm,
  title = {Decision-Metric Alignment in Latent World Models: Diagnostics and Action-Conditioned Objectives for {MPC} Planning},
  author = {Wang, Jiawei and Zuo, Yushen and Rui, Ke and
            Feng, Yichun and Li, Minglei},
  journal = {arXiv preprint arXiv:2608.18746},
  year = {2026},
  url = {https://arxiv.org/abs/2608.18746}
}

@article{ngc,
  title = {Latent World Models Should Plan with Distances Along the Latent Manifold},
  author = {You, Zunzhi and Tao, Linwei and Xu, Siyu and
            Wang, Yunke and Xu, Chang},
  journal = {arXiv preprint arXiv:2610.25013},
  year = {2026},
  url = {https://arxiv.org/abs/2610.25013}
}
}

\clearpage
\appendix
\renewcommand{\thepage}{S\arabic{page}}
\setcounter{page}{1}
\maketitlesupplementary

In this supplementary material, we examine the following questions about what UniTra learns and how effectively it supports inference across formulations.
\begin{itemize}
    \item Do UniTra's representations capture physical similarities between transitions and differences in their outcomes (Section~\ref{sec:supp_shared_structure})?
    \item How well does UniTra model forward, inverse, and backward dynamics (Section~\ref{sec:supp_dynamical_inference})?
    \item How closely do UniTra's forward and backward rollouts follow the recorded trajectories (Section~\ref{sec:supp_visual_rollouts})?
\end{itemize}
The remaining sections describe the tasks and datasets (Section~\ref{app:experimental_setup}), the implementations of UniTra and the baselines (Sections~\ref{app:unitra_implementation}, \ref{app:baseline_details}), and the evaluation protocols (Section~\ref{app:evaluation_protocols}).

\section{Transition Representations}
\label{sec:supp_shared_structure}

Sections~\ref{sec:unified_representations} and~\ref{sec:shared_dynamical_structure} examine whether representations of the same transition can be matched across formulations and whether they encode shared dynamical structure. Here, we ask two further questions about how UniTra's representations reflect physical similarities and differences between transitions.
\begin{enumerate}
    \item Are transitions that are close in the learned representation space also physically similar? (Section~\ref{sec:supp_complete_transition_structure})
    \item When one factor varies while another is held fixed, can the representations distinguish the resulting physical outcomes? (Section~\ref{sec:supp_physical_content})
\end{enumerate}

\subsection{Physical Similarity of Neighbors}
\label{sec:supp_complete_transition_structure}

\begin{table*}[!b]
    \centering
    \caption{\textbf{Physical similarity of neighbors retrieved across trajectories on \emph{Cube}.} For each query, the indicated component determines the candidate pool, which contains the 64 nearest transitions by physical distance in that component. Each method selects five neighbors from the pool. Each neighbor's score is its worst (largest) normalized physical rank across the initial state, action block, and resulting state, with each rank computed among all 448 candidates. Scores are averaged over the five neighbors and 300 queries. Lower scores indicate better joint matching. For UniTra and the random predictor, values are means $\pm$ sample standard deviations across three training runs. The final row averages the three pool scores within each run before aggregation across seeds. Bold indicates the lowest mean in each row.}
    \label{tab:supp_transition_structure}
    \begin{tabular}{lccc}
        \toprule
        Candidate-pool component
        & UniTra $\downarrow$
        & Random predictor $\downarrow$
        & Single-component ranking $\downarrow$ \\
        \midrule

        Initial physical state
        & $\mathbf{0.1866 \pm 0.0023}$
        & $0.2151 \pm 0.0064$
        & $0.3401$ \\

        Action block
        & $\mathbf{0.1254 \pm 0.0028}$
        & $0.1927 \pm 0.0071$
        & $0.3003$ \\

        Resulting physical state
        & $\mathbf{0.1883 \pm 0.0018}$
        & $0.2211 \pm 0.0047$
        & $0.3248$ \\

        \midrule
        Mean across pools
        & $\mathbf{0.1668 \pm 0.0013}$
        & $0.2097 \pm 0.0033$
        & $0.3217$ \\
        \bottomrule
    \end{tabular}
\end{table*}

We test whether nearby transitions in the learned representation space are also physically similar. Specifically, we examine whether neighbors retrieved from other trajectories are jointly similar to the query transition in their initial states, action sequences, and resulting states. On \emph{Cube}, we extract a 192-dimensional query representation for each transition under each of the three formulations ($\mathcal{F}$, $\mathcal{I}$, and $\mathcal{B}$). We concatenate the three representations to form a 576-dimensional retrieval descriptor. We use 300 held-out episodes for queries and 448 training episodes for candidates, taking one transition from each episode.

To test whether retrieved neighbors are similar across all three components when candidates are already close in one, we construct three candidate pools for each query, one for each component. For the initial and resulting states, we compute physical distances using the end-effector position and yaw, the gripper opening, and the cube position and yaw at the corresponding endpoint. For the action block, we compare the five-step action sequences coordinate by coordinate in temporal order. In each case, we scale coordinate differences using training-set statistics and compute their root mean square, using the shortest angular difference for yaw. For each component, we rank all 448 candidates by their physical distance to the query and retain the nearest 64. Within each pool, UniTra retrieves the five nearest neighbors by Euclidean distance in the learned descriptor space.

To assess joint matching, we score each retrieved neighbor by how well it matches the query in its least similar component. For each of the three components, we rank the neighbor by its physical distance to the query among all 448 candidates and normalize the rank to $[0,1]$, with $0$ denoting the nearest candidate and $1$ the farthest. The neighbor's score is the largest of its three normalized ranks, so a low score requires a close match in all three components. For each candidate pool, we average this score over the five retrieved neighbors and then over the 300 query transitions.

We use two controls to interpret retrieval performance. The \emph{random-predictor} control assesses the contribution of the learned prediction module. It retains the trained visual encoder and reinitializes the entire prediction module, including the Transformer backbone and the input and output mappings, using random seed 2026. It then applies the same retrieval procedure as UniTra to the same candidate pools. The \emph{single-component ranking} control assesses how well proximity in one component alone supports joint matching. For each pool, it selects the five candidates closest to the query in the physical component used to construct that pool.

Table~\ref{tab:supp_transition_structure} shows that UniTra retrieves neighbors with better joint physical matches than either control in all three candidate pools. Averaged across pools, UniTra's score is $0.1668$, compared with $0.2097$ for the random predictor and $0.3217$ for single-component ranking. This corresponds to a $20.5\%$ reduction relative to the random predictor, with the largest reduction in the action-block pool ($0.1927$ to $0.1254$). These results indicate that even when candidates are already close in one component, proximity in UniTra's representation space helps identify transitions from other trajectories that are jointly similar to the query in their initial states, action sequences, and resulting states.

\subsection{Distinguishing Physical Outcomes}
\label{sec:supp_physical_content}

We test whether UniTra’s transition representations distinguish the physical outcomes of controlled changes in initial contact geometry or action sequence. On PushT, we vary the block’s initial pose while holding the action sequence fixed, and vary the action sequence while holding the initial state fixed.

In both experiments, we extract 192-dimensional query representations from frozen UniTra models using single-transition windows ($L=1$). For each formulation evaluated in each experiment, we fit a separate ridge readout to predict three components of block motion over five low-level control steps: the two components of planar displacement and the wrapped change in orientation.

For each experiment, we split the 512 base configurations into three sets, using 256 for fitting, 128 for development, and 128 for scoring. We fit each readout on physically valid variants of the fitting configurations, standardize each feature and target coordinate using fitting-set statistics, and select the regularization strength that minimizes development MSE. On all physically valid scoring variants, we compute $R^2$ separately for each of the three motion coordinates and report their unweighted mean as macro $R^2$. We report results as the mean $\pm$ sample standard deviation across three training runs.

\begin{table}[t]
    \centering
    \small
    \setlength{\tabcolsep}{3pt}
    \caption{\textbf{Distinguishing the outcomes of different contact geometries on \emph{PushT}.} Each formulation uses a separately fitted readout to predict block motion under a fixed action sequence within each base configuration. Macro $R^2$ averages the coordinate-wise $R^2$ values for planar displacement and orientation change over all valid variants from the 128 scoring configurations. Matching is evaluated on 91 triplets, each comprising a no-contact, a translation-dominant, and a rotation-dominant case. Branch and complete matching report the percentages of individual cases and entire triplets matched correctly, respectively. Values are means $\pm$ sample standard deviations across three training runs. Bold indicates the highest mean in each column.}
    \label{tab:supp_contact_outcomes}
    \begin{tabular}{@{}cccc@{}} 
        \toprule
        Formulation & Macro $R^2$ & Branch match & Complete match \\
        \midrule
        $\mathcal{F}$
        & \textbf{0.404 \(\pm\) 0.062}
        & \textbf{79.6 \(\pm\) 1.4}
        & \textbf{71.4 \(\pm\) 2.9} \\
        $\mathcal{I}$
        & 0.312 \(\pm\) 0.005
        & 68.9 \(\pm\) 1.9
        & 56.4 \(\pm\) 3.4 \\
        $\mathcal{B}$
        & 0.319 \(\pm\) 0.017
        & 73.0 \(\pm\) 0.2
        & 64.5 \(\pm\) 1.7 \\
        \bottomrule
    \end{tabular}
\end{table}

\paragraph{Varying contact geometry.} We test whether UniTra's representations distinguish the contact outcomes that arise when the same action sequence is applied to a block in different initial poses. For each base configuration, we generate 63 variants by varying the block's initial pose while holding the initial agent state, goal, block shape, and five-step action sequence fixed. We evaluate triplets drawn from the same base configuration, each comprising one no-contact case, one translation-dominant case, and one rotation-dominant case.

We normalize the translation magnitude and the absolute wrapped change in orientation by fixed scales of approximately $9.80$ workspace units and $0.0946$ radians, respectively. A variant qualifies as a no-contact case if no contact occurs and both normalized magnitudes are at most $0.2$. For variants with contact, we classify the motion as translation-dominant or rotation-dominant if the corresponding normalized magnitude is at least $1$ and strictly exceeds the other. To form a triplet within a base configuration, we select the no-contact case with the smallest sum of normalized magnitudes. From each of the two contact regimes, we select the case with the largest difference between its dominant and nondominant magnitudes. This procedure yields 91 complete triplets in the scoring partition.

For each formulation and each triplet, we test whether the readout predictions can be matched to the simulated outcomes of their respective cases. We select the one-to-one pairing that minimizes the sum of squared distances between predictions and outcomes in standardized target coordinates. \emph{Branch matching} is the fraction of individual cases matched correctly, and \emph{complete matching} is the fraction of triplets in which all three cases are matched correctly. If multiple pairings attain the same minimum, we average each matching score over all optimal pairings. Under uniformly random pairing, chance performance is $1/3$ for branch matching and $1/6$ for complete matching.

Table~\ref{tab:supp_contact_outcomes} shows that the forward readout correctly matches all three outcomes in $71.4\%$ of triplets, compared with $16.7\%$ under random pairing. Across individual cases, its matching accuracy is $79.6\%$. These results indicate that, given the initial observation and a fixed action sequence, the forward representation distinguishes the different block motions produced by changes in contact geometry. The inverse and backward readouts also distinguish these outcomes, achieving complete matching accuracies of $56.4\%$ and $64.5\%$, respectively. Both formulations have access to the resulting observation.

\begin{table}[!t]
    \centering
    \small
    \setlength{\tabcolsep}{3pt}
    \caption{\textbf{Distinguishing the outcomes of different action sequences on \emph{PushT}.} The forward readout ($\mathcal{F}$) predicts the motion of the block when different action sequences are executed from the same initial state. Macro $R^2$ measures prediction accuracy across all valid variants from the 128 scoring configurations. Branch-matching accuracy (\%) measures how often the predicted motions are correctly matched to the observed outcomes. We evaluate matching on $512$ controlled triplets from $128$ of these configurations, weighting each configuration equally. For $\mathcal{F}$, we report the mean $\pm$ sample standard deviation across three training runs. Uniformly random pairing has an expected matching accuracy of $33.3\%$.}
    \label{tab:supp_action_outcomes}
    \begin{tabular}{@{}ccc@{}}
        \toprule
        Method & Macro $R^2$ & Branch match \\
        \midrule
        $\mathcal{F}$
        & $0.516 \pm 0.017$
        & $\mathbf{71.5 \pm 2.8}$ \\
        \midrule
        Random pairing
        & --
        & $33.3$ \\
        \bottomrule
    \end{tabular}
\end{table}

\paragraph{Varying action sequences.} For forward planning, the transition representation needs to capture how different action sequences affect future physical outcomes from the same initial state. We examine this property by executing three distinct five-step command sequences from the same full simulator state, with the sum of the five commands held fixed in each coordinate. We fit a separate ridge readout to predict block motion from the forward representations of these action variants.

To test whether the readout distinguishes different block motions when the agent ends in similar positions, we select triplets of action sequences for which the final agent positions are pairwise at most $5$ workspace units apart and the final block positions are pairwise at least $10$ workspace units apart. This yields $512$ triplets from $128$ base configurations in the scoring partition. For each triplet, we match the three predicted block motions to the three simulated outcomes using the same minimum-cost pairing rule. Random pairing gives a branch-matching accuracy of $33.3\%$. We average the triplet scores within each base configuration and then average the $128$ configuration means, giving each configuration equal weight.

Table~\ref{tab:supp_action_outcomes} shows that, on the controlled subset, the forward readout matches predicted block motions to their simulated outcomes with an accuracy of $(71.5 \pm 2.8)\%$, compared with $33.3\%$ under random pairing. Across all valid action variants from the 128 scoring base configurations, the readout achieves a macro $R^2$ of $0.516 \pm 0.017$. Together, the two experiments indicate that UniTra's forward representation distinguishes changes in block motion arising from differences in initial contact geometry under fixed commands and from differences in the command sequence under a fixed initial state.

\section{Inference Across Dynamical Formulations}
\label{sec:supp_dynamical_inference}

In addition to capturing shared dynamical structure, each transition representation must retain sufficient information to support its corresponding dynamics readout (Section~\ref{sec:problem-formulation}). This requirement motivates the following four questions.
\begin{enumerate}
    \item How accurately can the resulting physical state be recovered from the forward representation?
    \item Can actions inferred from endpoint observations reproduce the observed outcome?
    \item How accurately can the initial physical state be recovered from the backward representation?
    \item Is each endpoint state more accurately recovered from the formulation that predicts it?
\end{enumerate}

\subsection{Forward Physical State Readout}
\label{sec:supp_forward_readout}

\begin{table*}[!htbp]
\centering
\caption{\textbf{Forward physical-state readout on \emph{PushT}.} Given three observation--action pairs, each model predicts the embedding of the next sampled frame without observing it. Linear and MLP probes use the 192-dimensional hidden representation before each model's prediction layer to estimate agent location, block location, block angle, and agent velocity at that frame. Both models use the same episode-disjoint splits. Across three training runs, we report MSE on standardized targets (mean $\pm$ standard deviation) and mean Pearson correlation ($r$). Bold indicates the lower mean MSE and the higher mean $r$ for each property and probe.}
\label{tab:pusht_next_frame_physical_probe}
\begin{tabular}{llcccc}
\toprule
& & \multicolumn{2}{c}{Linear} & \multicolumn{2}{c}{MLP} \\
\cmidrule(lr){3-4}
\cmidrule(lr){5-6}
Property & Model
& MSE $\downarrow$ & Pearson $r$ $\uparrow$
& MSE $\downarrow$ & Pearson $r$ $\uparrow$ \\
\midrule

\multirow{2}{*}{Agent Location}
& LeWM
& $0.0500 \pm 0.0031$ & $0.974$
& $0.0216 \pm 0.0021$ & $0.989$ \\
& \textbf{UniTra}
& $\mathbf{0.0124 \pm 0.0008}$ & $\mathbf{0.994}$
& $\mathbf{0.0046 \pm 0.0007}$ & $\mathbf{0.998}$ \\
\midrule

\multirow{2}{*}{Block Location}
& LeWM
& $\mathbf{0.0441 \pm 0.0022}$ & $\mathbf{0.977}$
& $0.0188 \pm 0.0012$ & $0.990$ \\
& \textbf{UniTra}
& $0.0445 \pm 0.0031$ & $0.976$
& $\mathbf{0.0171 \pm 0.0025}$ & $\mathbf{0.991}$ \\
\midrule

\multirow{2}{*}{Block Angle}
& LeWM
& $0.0527 \pm 0.0030$ & $0.972$
& $0.0291 \pm 0.0005$ & $0.985$ \\
& \textbf{UniTra}
& $\mathbf{0.0512 \pm 0.0069}$ & $\mathbf{0.973}$
& $\mathbf{0.0240 \pm 0.0046}$ & $\mathbf{0.988}$ \\
\midrule

\multirow{2}{*}{Agent Velocity}
& LeWM
& $0.5933 \pm 0.0486$ & $0.679$
& $0.5518 \pm 0.0351$ & $0.701$ \\
& \textbf{UniTra }
& $\mathbf{0.2130 \pm 0.0132}$ & $\mathbf{0.896}$
& $\mathbf{0.2760 \pm 0.0014}$ & $\mathbf{0.862}$ \\
\bottomrule
\end{tabular}
\end{table*}

Under the forward formulation, UniTra predicts the latent state of the next observation. We further examine how accurately the physical state at that time can be read out from the forward query representation $h_t^{(\mathcal{F})}$. On \emph{PushT}, UniTra and LeWM each receive three observation--action pairs and predict the embedding of the next sampled frame, five low-level control steps after the last observation. We freeze both models and train linear and MLP probes to predict the agent location, block location, block angle, and agent velocity at that frame. We use the same episode-disjoint splits for both models.

Table~\ref{tab:pusht_next_frame_physical_probe} shows that the clearest differences between UniTra and LeWM are in agent location and velocity. With a linear probe, UniTra achieves lower MSE than LeWM for both agent location (0.0124 vs.\ 0.0500) and agent velocity (0.2130 vs.\ 0.5933). For agent velocity, Pearson correlation also increases from 0.679 to 0.896. UniTra retains its advantage on both quantities with an MLP probe. The differences are smaller for block location and angle. LeWM has a slight advantage for block location with a linear probe, while UniTra achieves lower MSE and higher correlation for both block quantities with an MLP probe.

These results provide evidence that UniTra's forward query representation retains information about the next physical state. UniTra's advantage over LeWM is most pronounced for agent location and velocity, both of which can be read out more accurately even with a linear probe.

\subsection{Inverse Action Inference}
\label{sec:supp_inverse_action}

Given the initial and final observations of a transition, UniTra uses its inverse formulation to infer the intervening action block. We test whether executing the inferred actions from the same initial state reproduces the physical outcome of the recorded actions.

On PushT and Cube, we compare UniTra and SMWM~\cite{smwm} on their ability to infer a five-step action block from the initial and final observations. We evaluate both how closely the inferred controls match the recorded controls and how closely they reproduce the recorded physical outcome.

For the first measure, we compute the root mean squared error (RMSE) between the inferred and recorded action blocks in standardized action coordinates. For the second, we execute each block separately from the same restored simulator state and compare the resulting states after five control steps. Table~\ref{tab:supp_inverse_state_components} lists the state components used for each task. We measure errors in block angle and end-effector yaw using the shortest angular difference modulo $2\pi$, and errors in cube orientation using the quaternion geodesic distance. We normalize each component error using its training-set scale. For each checkpoint, we report the final-state normalized root mean squared error (NRMSE) as the square root of the mean squared normalized error across trials and components.

\begin{table*}[t]
    \centering
    \small
    \setlength{\tabcolsep}{2pt}
    \newcommand{\invstatehead}[1]{%
        \makebox[0.07\textwidth][c]{#1}%
    }
    \caption{Physical quantities used to compute final-state NRMSE for PushT and Cube. The entries show how many scalar error components each quantity contributes to the metric.}
    \label{tab:supp_inverse_state_components}
    \begin{tabular*}{\textwidth}{@{\extracolsep{\fill}}l*{12}{c}@{}}
        \toprule
        \multirow{2}{*}[-0.5ex]{Task}
        & \multicolumn{2}{c}{Agent}
        & \multicolumn{2}{c}{Object}
        & \multicolumn{2}{c}{Joints}
        & \multicolumn{2}{c}{End-effector}
        & \multicolumn{3}{c}{Gripper}
        & \multirow{2}{*}[-0.5ex]{Total} \\
        \cmidrule(lr){2-3}
        \cmidrule(lr){4-5}
        \cmidrule(lr){6-7}
        \cmidrule(lr){8-9}
        \cmidrule(lr){10-12}
        & \invstatehead{Position}
        & \invstatehead{Velocity}
        & \invstatehead{Position}
        & \invstatehead{Orientation}
        & \invstatehead{Position}
        & \invstatehead{Velocity}
        & \invstatehead{Position}
        & \invstatehead{Yaw}
        & \invstatehead{Opening}
        & \invstatehead{Contact}
        & \invstatehead{Velocity}
        & \\
        \midrule
        PushT
        & 2 & 2
        & 2 & 1
        & -- & --
        & -- & --
        & -- & -- & --
        & 7 \\
        Cube
        & -- & --
        & 3 & 1
        & 6 & 6
        & 3 & 1
        & 1 & 1 & 1
        & 23 \\
        \bottomrule
    \end{tabular*}
\end{table*}

Table~\ref{tab:supp_inverse_action} shows that UniTra and SMWM achieve similar mean action RMSE on both tasks. UniTra's mean final-state NRMSE is $3.5\%$ lower than SMWM's on PushT and $4.3\%$ lower on Cube. On average, the action blocks inferred by UniTra's predictor therefore lead to final physical states closer to those reached by the recorded controls.

\begin{table}[!b]
    \centering
    \small
    \setlength{\tabcolsep}{4pt}
    \caption{Inverse action inference on PushT and Cube. Action RMSE measures the discrepancy between inferred and recorded controls in standardized action coordinates. Final-state NRMSE measures the discrepancy between the physical states reached by executing the two action blocks from the same initial state. Values are means $\pm$ sample standard deviations across three training runs. Bold highlights the lower mean for each task and metric.}
    \label{tab:supp_inverse_action}
    \begin{tabular}{@{}llcc@{}}
        \toprule
        Task & Method & Action RMSE $\downarrow$ & Final-state NRMSE $\downarrow$ \\
        \midrule
        \multirow{2}{*}{PushT}
        & UniTra & \textbf{0.3104 \(\pm\) 0.0012} & \textbf{0.1797 \(\pm\) 0.0032} \\
        & SMWM   & 0.3133 \(\pm\) 0.0041 & 0.1863 \(\pm\) 0.0041 \\
        \midrule
        \multirow{2}{*}{Cube}
        & UniTra & \textbf{0.2979 \(\pm\) 0.0101} & \textbf{0.2381 \(\pm\) 0.0091} \\
        & SMWM   & 0.2991 \(\pm\) 0.0031 & 0.2488 \(\pm\) 0.0044 \\
        \bottomrule
    \end{tabular}
\end{table}

\subsection{Backward State Inference}
\label{sec:supp_backward_state}

We ask how accurately UniTra's backward query representation encodes the system's configuration and motion at the start of a transition. The backward formulation predicts an embedding of the initial observation. To assess what physical information the query retains, we use a readout to recover the initial physical state from the query representation.

\paragraph{Physical-state readout.} On PushT, we follow the probing protocol in Section~\ref{app:physical_state_readout}. We use the backward ($\mathcal{B}$) query representation of the final transition in each three-transition window ($L=3$) to recover the physical state at the start of that transition. For each physical property, we fit a linear probe and an MLP probe separately. For each linear probe, we select the ridge regularization strength that minimizes validation MSE.

For comparison, we train LeWM-B, a variant of LeWM~\cite{lewm} adapted for backward prediction. We retain LeWM's architecture and training configuration but withhold the penultimate observation in each four-frame clip. Given the other three observations and all three action blocks, LeWM-B predicts the embedding of the withheld observation, which marks the start of the final transition. We evaluate physical-state readout for LeWM-B using the same probing protocol as for UniTra.

\begin{table*}[!htbp]
\centering
\caption{\textbf{Backward physical-state readout on \emph{PushT}.} Linear and MLP probes estimate each physical property at the start of the final transition in a three-transition window. We report the mean and standard deviation of MSE on standardized targets and the mean Pearson correlation ($r$) across three training runs. Bold values indicate the lower mean MSE and the higher mean $r$.}
\label{tab:supp_backward_readout}
\begin{tabular}{llcccc}
\toprule
& & \multicolumn{2}{c}{Linear} & \multicolumn{2}{c}{MLP} \\
\cmidrule(lr){3-4}
\cmidrule(lr){5-6}
Property & Model
& MSE $\downarrow$ & Pearson $r$ $\uparrow$
& MSE $\downarrow$ & Pearson $r$ $\uparrow$ \\
\midrule

\multirow{2}{*}{Agent Location}
& LeWM-B
& $0.1809 \pm 0.0047$ & $0.902$
& $0.1009 \pm 0.0035$ & $0.947$ \\
& \textbf{UniTra}
& $\mathbf{0.0118 \pm 0.0006}$ & $\mathbf{0.994}$
& $\mathbf{0.0038 \pm 0.0002}$ & $\mathbf{0.998}$ \\
\midrule

\multirow{2}{*}{Block Location}
& LeWM-B
& $0.0830 \pm 0.0031$ & $0.955$
& $0.0275 \pm 0.0023$ & $0.985$ \\
& \textbf{UniTra}
& $\mathbf{0.0398 \pm 0.0017}$ & $\mathbf{0.979}$
& $\mathbf{0.0144 \pm 0.0012}$ & $\mathbf{0.992}$ \\
\midrule

\multirow{2}{*}{Block Angle}
& LeWM-B
& $0.1671 \pm 0.0191$ & $0.910$
& $0.0771 \pm 0.0080$ & $0.960$ \\
& \textbf{UniTra}
& $\mathbf{0.0506 \pm 0.0070}$ & $\mathbf{0.974}$
& $\mathbf{0.0216 \pm 0.0027}$ & $\mathbf{0.989}$ \\
\midrule

\multirow{2}{*}{Agent Velocity}
& LeWM-B
& $0.8570 \pm 0.0264$ & $0.411$
& $0.8608 \pm 0.0017$ & $0.424$ \\
& \textbf{UniTra}
& $\mathbf{0.1142 \pm 0.0116}$ & $\mathbf{0.940}$
& $\mathbf{0.1816 \pm 0.0060}$ & $\mathbf{0.904}$ \\
\bottomrule
\end{tabular}
\end{table*}

\begin{table*}[!b]
    \centering
    \caption{\textbf{Physical-state readout at both transition endpoints on \emph{PushT}.} For each query representation ($\mathcal{B}$ or $\mathcal{F}$) and each endpoint (start or end of the final transition), we fit separate linear and MLP probes to predict the eight-dimensional physical state. Across three training runs, we report the mean and standard deviation of MSE on standardized targets and the mean Pearson correlation ($r$). Bold values indicate the lower mean MSE and the higher mean $r$ for each endpoint and probe type.}
    \label{tab:supp_backward_temporal}
    \begin{tabular}{lccccc}
        \toprule
        & & \multicolumn{2}{c}{Linear}
            & \multicolumn{2}{c}{MLP} \\
        \cmidrule(lr){3-4}
        \cmidrule(lr){5-6}
        Prediction target & Formulation
        & MSE $\downarrow$ & Pearson $r$ $\uparrow$
        & MSE $\downarrow$ & Pearson $r$ $\uparrow$ \\
        \midrule

        \multirow{2}{*}{Backward target}
        & $\mathcal{B}$
        & $\mathbf{0.0562 \pm 0.0035}$ & $\mathbf{0.9705}$
        & $\mathbf{0.0599 \pm 0.0020}$ & $\mathbf{0.9685}$ \\
        & $\mathcal{F}$
        & $0.0792 \pm 0.0029$ & $0.9580$
        & $0.0862 \pm 0.0020$ & $0.9541$ \\
        \midrule

        \multirow{2}{*}{Forward target}
        & $\mathcal{B}$
        & $0.0885 \pm 0.0026$ & $0.9554$
        & $0.0972 \pm 0.0033$ & $0.9511$ \\
        & $\mathcal{F}$
        & $\mathbf{0.0803 \pm 0.0040}$ & $\mathbf{0.9597}$
        & $\mathbf{0.0867 \pm 0.0016}$ & $\mathbf{0.9565}$ \\
        \bottomrule
    \end{tabular}
\end{table*}

As shown in Table~\ref{tab:supp_backward_readout}, both linear and MLP probes recover all four physical properties with lower mean MSE and higher mean Pearson correlation when using UniTra's backward representation than when using LeWM-B's. For agent location, the linear probe achieves a mean MSE of $0.0118$ with UniTra, compared with $0.1809$ with LeWM-B. For agent velocity, mean MSE falls from $0.8570$ to $0.1142$, and mean Pearson correlation rises from $0.411$ to $0.940$. These results indicate that both the physical configuration and the agent's motion at the start of the final transition are more accurately recoverable from UniTra's backward representation, even with a linear probe.

\paragraph{Physical-state readout at both transition endpoints.} We ask two questions. Is the initial physical state more accurately recoverable from the backward query than from the forward query? Conversely, is the final physical state more accurately recoverable from the forward query than from the backward query?

Using the same PushT clips, we probe UniTra's backward ($\mathcal{B}$) and forward ($\mathcal{F}$) query representations of the final transition. For each representation, we fit a linear probe and an MLP probe for each endpoint. Each probe jointly predicts the eight-dimensional physical state at its assigned endpoint, comprising the agent and block locations, the sine and cosine of the block angle, and the agent velocity.

Table~\ref{tab:supp_backward_temporal} shows that both probe types recover the initial state more accurately from the backward query ($\mathcal{B}$) and the final state more accurately from the forward query ($\mathcal{F}$). With linear probes, the mean MSE for the initial state is $0.0562$ for $\mathcal{B}$ and $0.0792$ for $\mathcal{F}$. For the final state, the ordering reverses: $\mathcal{F}$ yields a lower mean MSE than $\mathcal{B}$ ($0.0803$ vs.\ $0.0885$). Mean Pearson correlation favors the same query at each endpoint for both probe types.

\section{Visualizing Latent Rollouts}
\label{sec:supp_visual_rollouts}

We examine how closely UniTra's latent rollouts follow recorded trajectories when each predicted state is used as input to the next step. Starting from a single observation and using the recorded actions, we visualize short forward and backward rollouts across all four tasks. We then extend the forward rollout on PushT to examine how closely the predicted block motion follows the recorded trajectory over 75 control steps.

\paragraph{Image decoding.} To visualize latent rollouts, we freeze UniTra and LeWM~\cite{lewm} and train a separate image decoder for each model on each task. Each decoder maps a 192-dimensional state embedding $z$ to a $7\times7$ feature map with 128 channels. Five successive blocks each apply $2\times$ bilinear upsampling, a padded $3\times3$ convolution, GroupNorm~\cite{groupnorm} with eight groups, and a GELU activation. The blocks have 96, 64, 48, 32, and 16 output channels, respectively. A final padded $3\times3$ convolution followed by a sigmoid produces a $224\times224$ RGB image.

For each task, both decoders use the same 16,384 training frames and the same 2,048 validation frames, drawn from the corresponding episode splits used to train and validate the world models. We train each decoder with a weighted pixelwise $\ell_1$ loss on RGB targets scaled to $[0,1]$. A pixel receives a weight of $4$ if any target channel is below $0.95$ and a weight of $1$ otherwise. On PushT, we override this rule with a weight of $20$ for pixels satisfying both $B-R>0.15$ and $B-G>0.10$, where $R$, $G$, and $B$ are the target channel values. We train for 20 epochs using AdamW with a learning rate of $10^{-3}$, a weight decay of $10^{-4}$, and a batch size of 64. For each decoder, we select the checkpoint with the lowest validation loss.

\subsection{Bidirectional Rollouts}
\label{sec:supp_bidirectional_visual}

Starting from a single observation at $t=0$, UniTra recursively infers the two preceding latent states using its backward formulation ($\mathcal{B}$) and predicts the next three latent states using its forward formulation ($\mathcal{F}$). For each task, both rollouts use the same UniTra checkpoint. Each prediction is conditioned on the recorded action block for the corresponding transition, which spans five low-level control steps. For the forward comparison, LeWM starts from the same observation and uses the same three action blocks.

\begin{figure*}[!t]
  \centering
  \includegraphics[width=\textwidth]{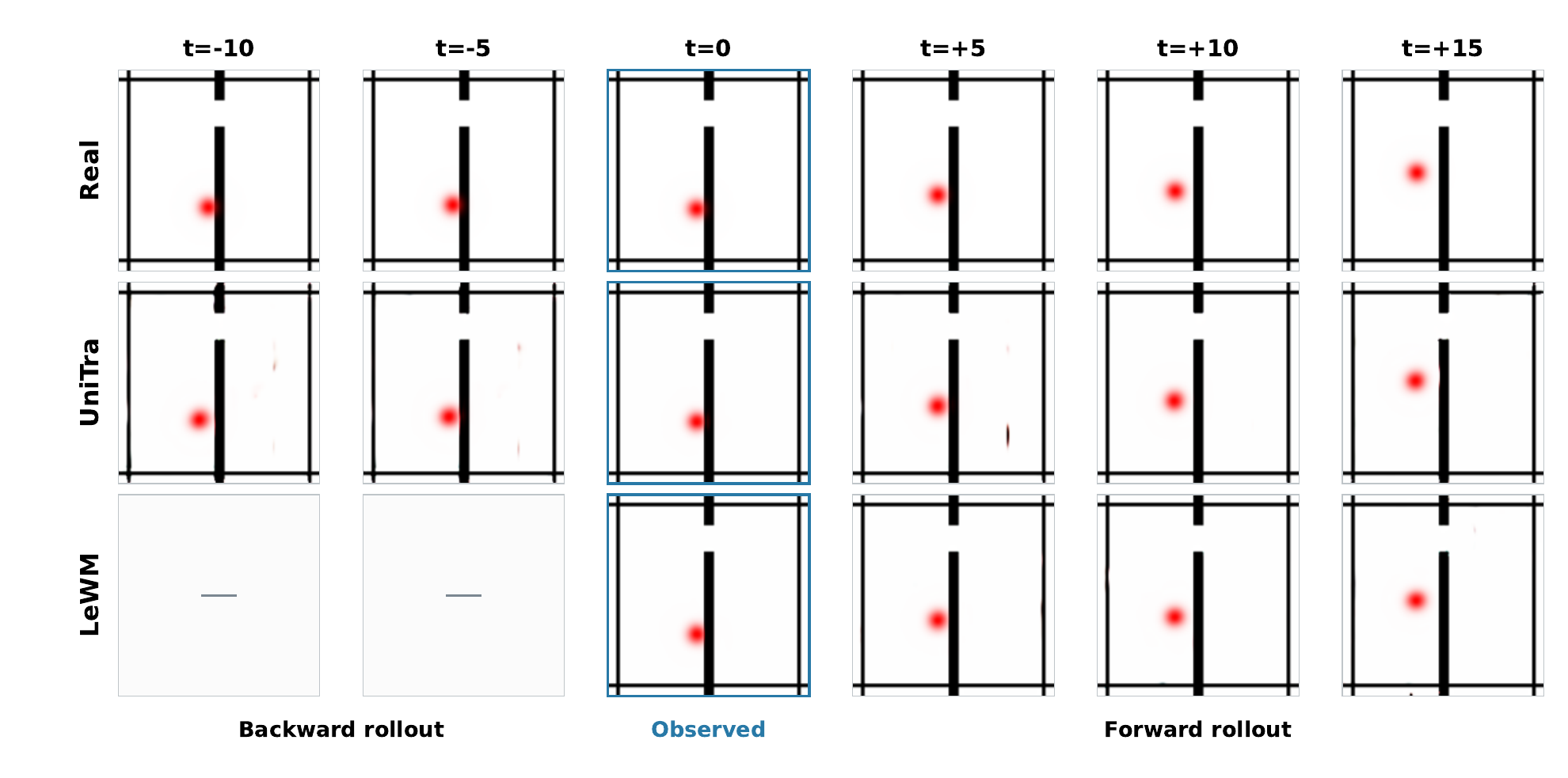}
  \caption{\textbf{Bidirectional rollout on \emph{TwoRoom}.} The blue-bordered column (``Observed'') shows the recorded frame at $t=0$ and each model's reconstruction of that frame. From this observation, UniTra uses the recorded actions to infer two past states and predict three future states. LeWM provides the forward-rollout comparison. The remaining columns show the recorded frames alongside images decoded from the corresponding latent states. Adjacent columns are five low-level control steps apart.}
  \label{fig:supp_short_tworoom}
\end{figure*}

\begin{figure*}[!b]
  \centering
  \includegraphics[width=\textwidth]{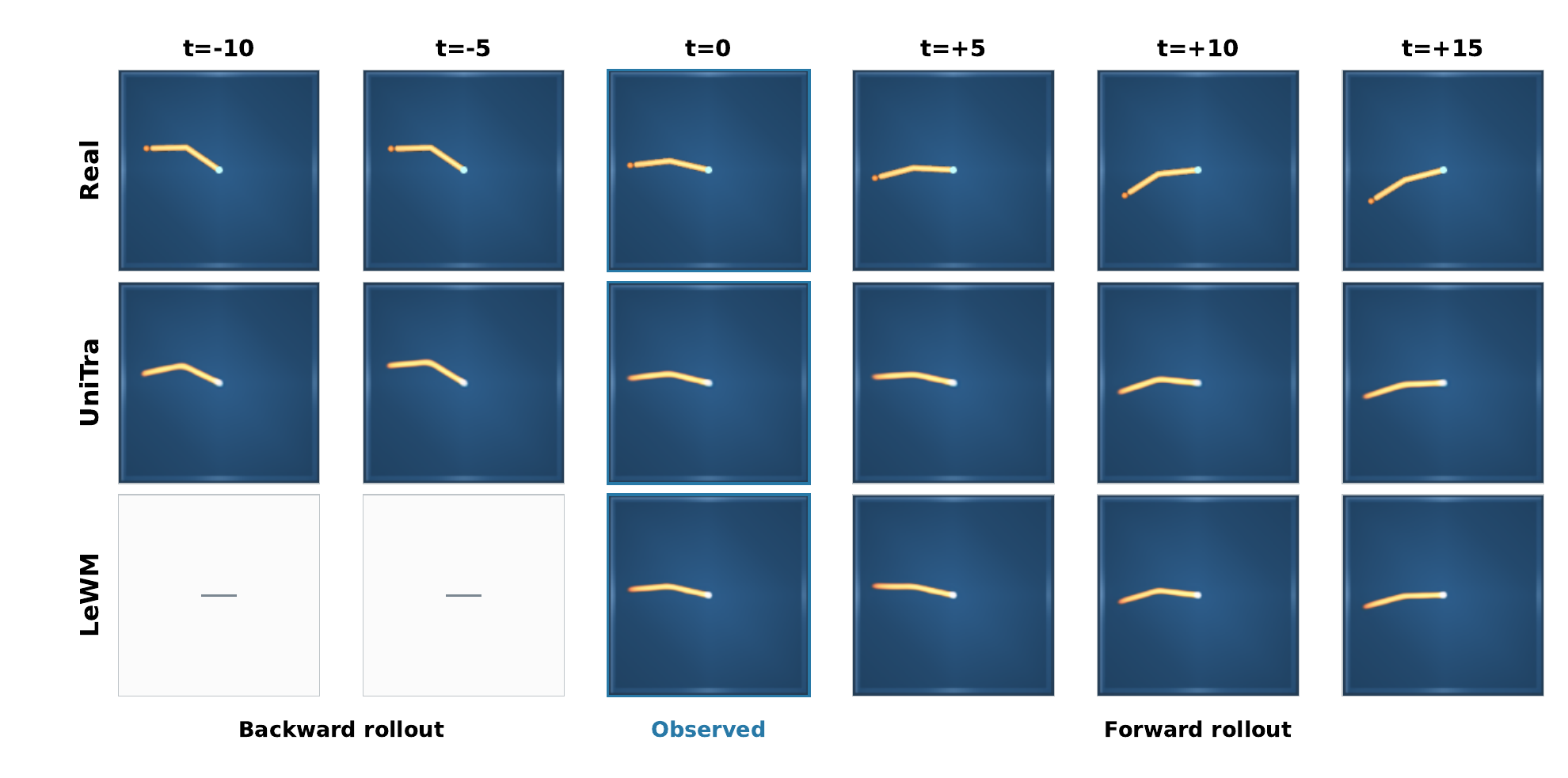}
  \caption{\textbf{Bidirectional rollout on \emph{Reacher}.} The layout and inputs follow Fig.~\ref{fig:supp_short_tworoom}. UniTra captures the arm's bent configuration at $t=-10$ and $t=-5$. At $t=+15$, both UniTra and LeWM predict a nearly horizontal proximal link, whereas the recorded link slopes upward to the right.}
  \label{fig:supp_short_reacher}
\end{figure*}

\begin{figure*}
  \centering
  \includegraphics[width=\textwidth]{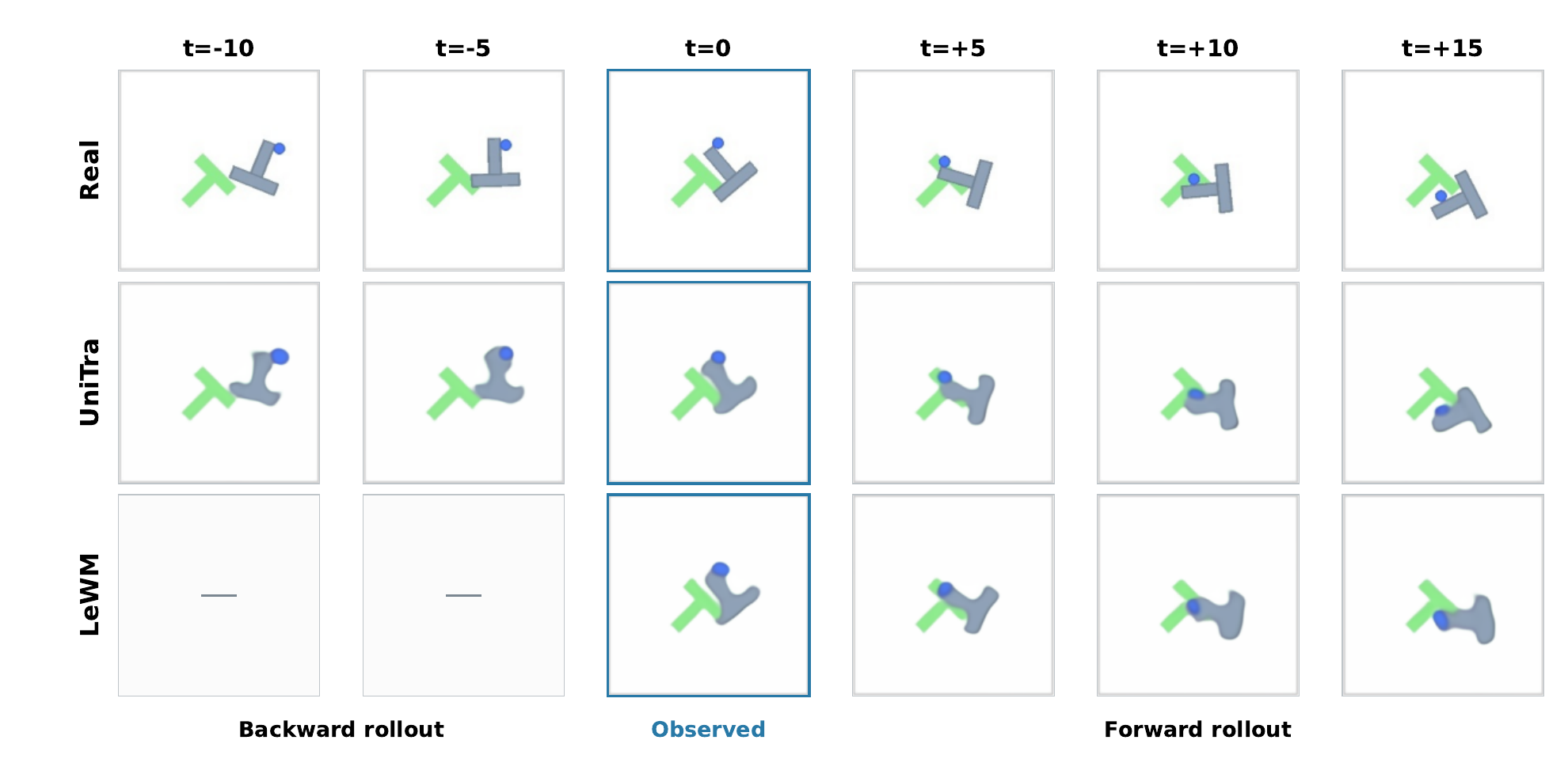}
  \caption{\textbf{Bidirectional rollout on \emph{PushT}.}
  The layout and inputs follow Fig.~\ref{fig:supp_short_tworoom}.
  At $t=+15$, the crossbar of the recorded T-shaped block tilts to the left at its upper end. UniTra captures this tilt more closely than LeWM, whose decoded crossbar remains nearly vertical.}
  \label{fig:supp_short_pusht}
  \par\vspace{8pt}
  \includegraphics[width=\textwidth]{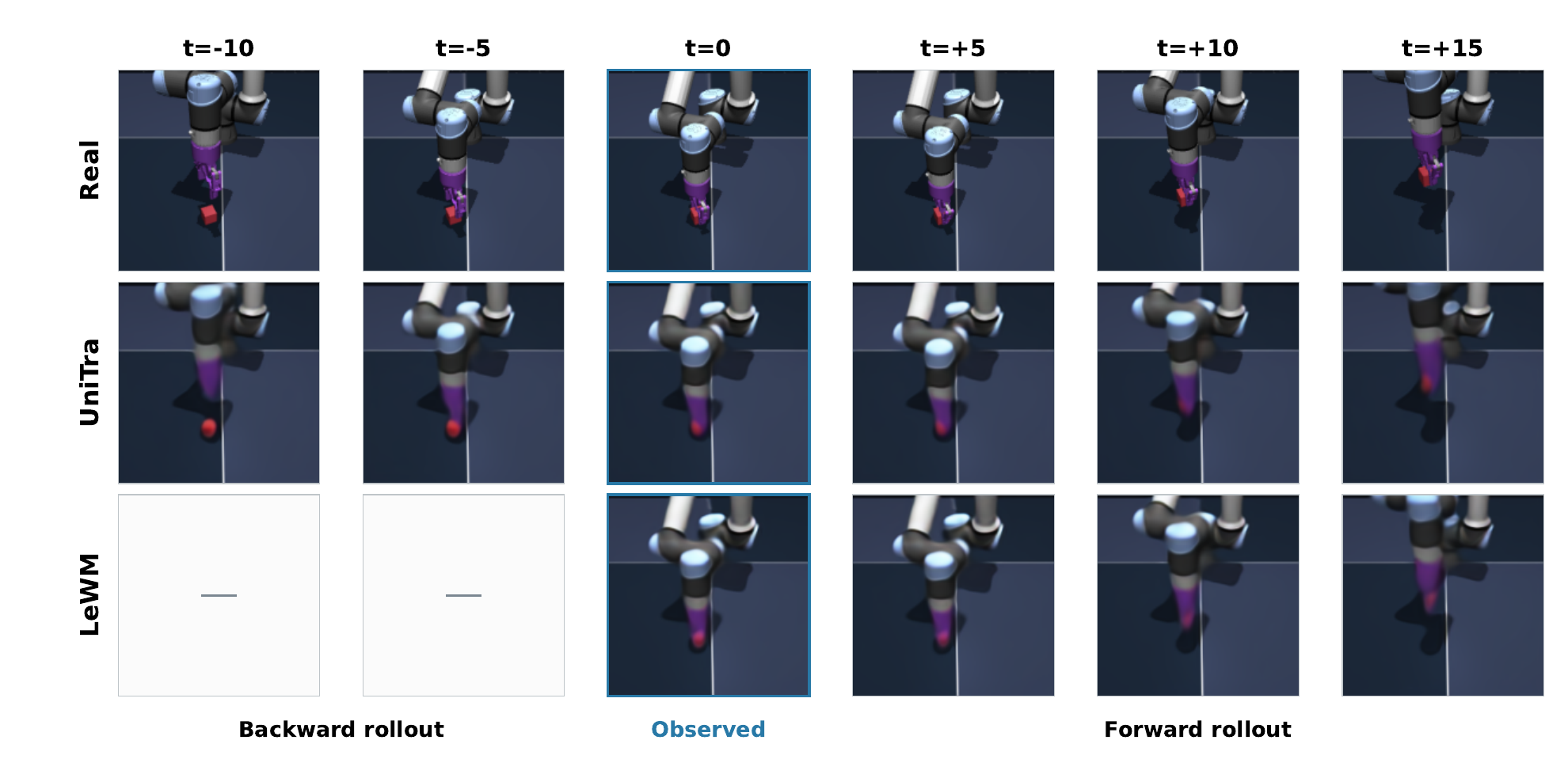}
  \caption{\textbf{Bidirectional rollout on \emph{Cube}.}
  The layout and inputs follow Fig.~\ref{fig:supp_short_tworoom}.}
  \label{fig:supp_short_cube}
\end{figure*}

During forward rollout, both models start with one latent--action pair. At each subsequent step, they pair the predicted latent state with the next recorded action block and retain up to the three most recent pairs as context. UniTra's backward rollout uses a single transition at each step: given the later latent state and the action block leading to it, the model infers the preceding latent state. Figures~\ref{fig:supp_short_tworoom}--\ref{fig:supp_short_cube} compare the decoded rollouts with the corresponding recorded frames on all four tasks.

\subsection{Long-Horizon Forward Rollout}
\label{sec:supp_long_visual}

To examine how well the models track block rotation over a longer horizon, we extend the forward rollout from the same initial frame of the PushT episode shown in Fig.~\ref{fig:supp_short_pusht}. Both models recursively predict latent states over 15 recorded action blocks, spanning 75 low-level control steps.

\begin{figure*}[t]
  \centering
  \includegraphics[width=\textwidth]{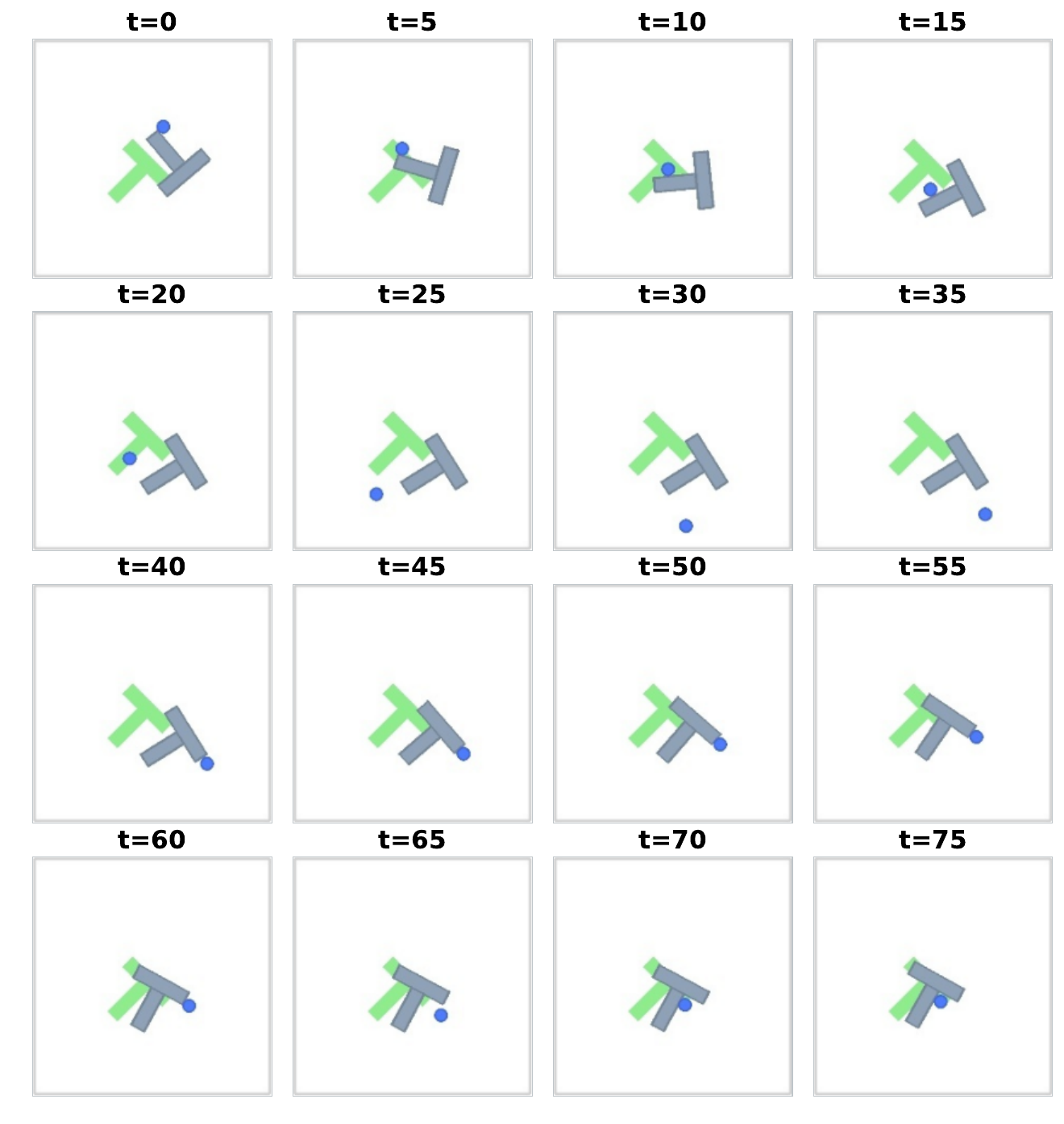}
  \caption{\textbf{Recorded \emph{PushT} trajectory over 75 control steps.}
    The $4\times4$ grid shows 16 frames at five-step intervals from $t=0$ to $t=75$, read left to right across each row and from top to bottom.
    The block's orientation changes little from $t=20$ to $t=40$, and the block rotates further from $t=45$ to $t=75$.}
  \label{fig:supp_long_real}
\end{figure*}

\begin{figure*}[t]
  \centering
  \includegraphics[width=\textwidth]{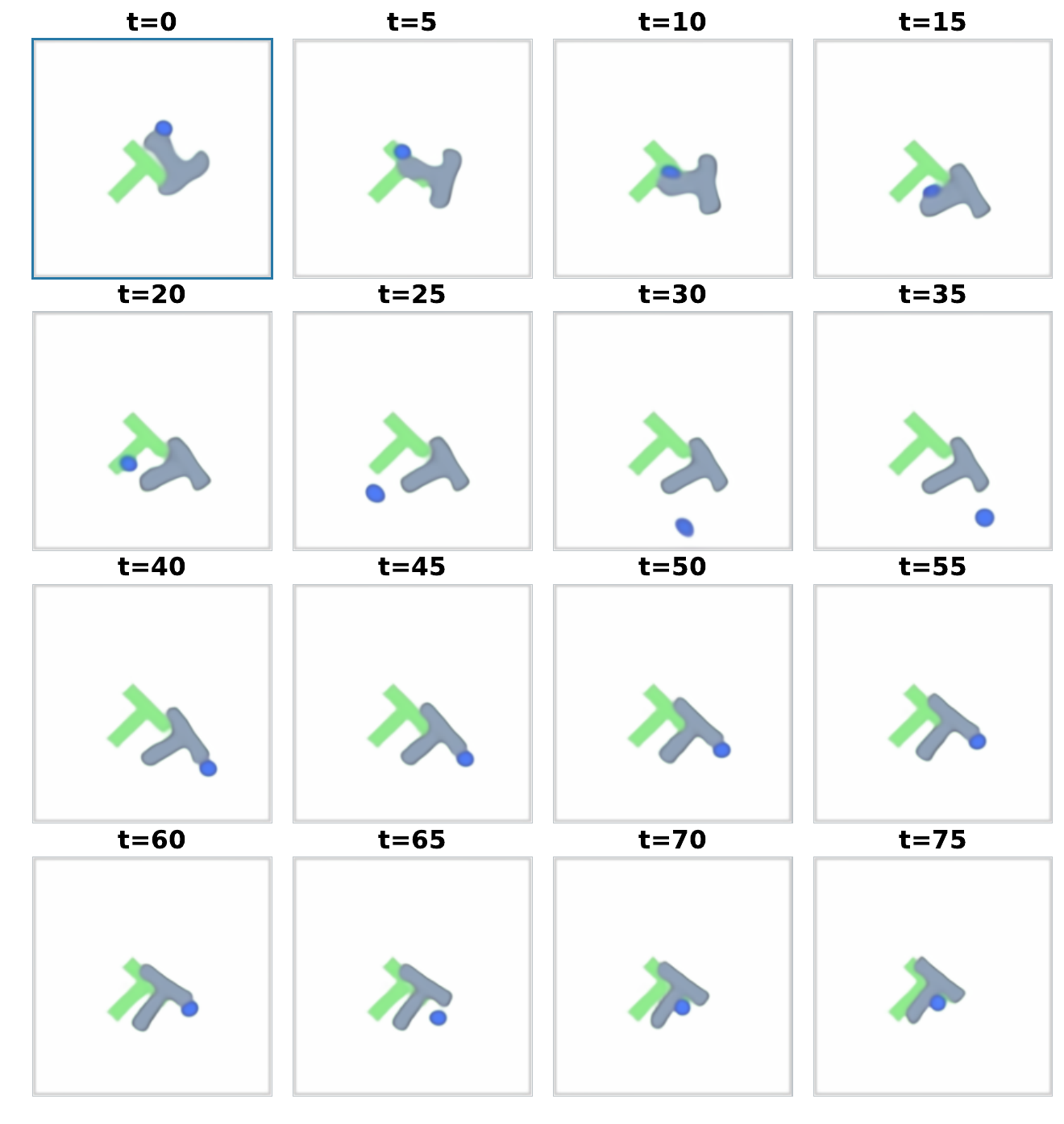}
  \caption{\textbf{UniTra forward rollout on \emph{PushT} over 75 control steps.} The time points and panel layout match those in Fig.~\ref{fig:supp_long_real}. The blue-bordered panel shows a reconstruction of the initial observation. Each subsequent panel shows an image decoded from a recursively predicted latent state. From $t=45$ to $t=75$, the block in the decoded frames rotates in the same direction as in the recorded trajectory.}
  \label{fig:supp_long_unitra}
\end{figure*}

\begin{figure*}[t]
  \centering
  \includegraphics[width=\textwidth]{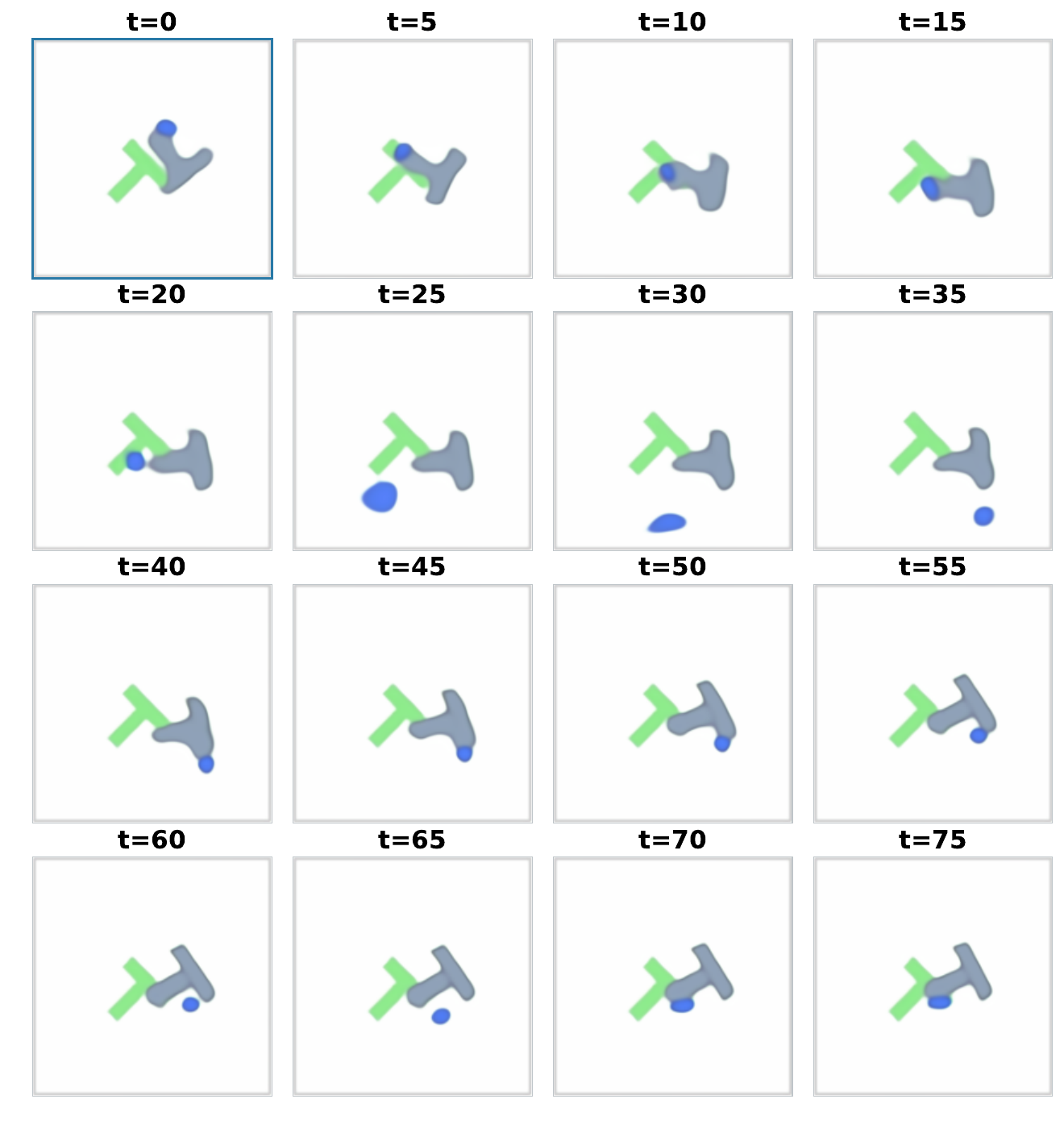}
  \caption{\textbf{LeWM forward rollout on \emph{PushT} over 75 control steps.} The time points and panel layout match those in Fig.~\ref{fig:supp_long_real}. The blue-bordered first panel shows a reconstruction of the initial observation. Each subsequent panel shows an image decoded from a recursively predicted latent state. From $t=60$ to $t=75$, the block's orientation in the decoded frames differs visibly from its orientation in the corresponding recorded frames.}
  \label{fig:supp_long_lewm}
\end{figure*}

Figures~\ref{fig:supp_long_real}--\ref{fig:supp_long_lewm} compare the decoded rollouts with the real trajectory. The block's orientation changes little from $t=20$ to $t=40$, then changes more visibly from $t=45$ to $t=75$. UniTra follows this later rotation more closely than LeWM, particularly over the final 15 control steps.

\section{Tasks and Datasets}
\label{app:experimental_setup}

For each task, all world models use the same trajectory data and simulator configuration. We describe the task definitions, success criteria, and data preparation used in our experiments.

\subsection{Evaluation Tasks}
\label{app:tasks_success}

The benchmark suite comprises four continuous-control tasks spanning planar navigation, planar reaching, planar pushing, and three-dimensional manipulation.
Figure~\ref{fig:environments} shows a representative observation from each task.
The world models receive RGB observations and action blocks; simulator state is used for initialization, goal specification, success checking, and physical-state probes.

\paragraph{TwoRoom.}
TwoRoom~\cite{pldm} is a planar navigation benchmark consisting of two rooms separated by a wall and connected by a doorway.
The agent starts in one room and must reach a target sampled in the other room using planar controls.
A trial is successful when the Euclidean distance between the agent and its target is below $16$.

\paragraph{Reacher.}
Reacher~\cite{dmcontrol} is a continuous-control task with a two-joint arm moving in a plane.
Planning goals are specified by target joint configurations.
A trial is successful when the absolute error is below $0.05$ radians for every joint.

\paragraph{PushT.}
PushT~\cite{diffusionpolicy,dinowm} is a continuous two-dimensional manipulation task in which a planar agent pushes a T-shaped block toward a target pose.
A trial is successful when the norm of the concatenated agent--block position errors is below $20$ and the block-angle error is below $\pi/9$ after the environment's periodic angle adjustment.

\paragraph{Cube.}
Cube is the single-cube variant of OGBench~\cite{ogbench}.
A robotic arm manipulates the cube in three-dimensional space using five control coordinates for end-effector translation, yaw, and gripper motion.
A trial is successful when the Euclidean cube-position error is at most $0.04$ meters.

\subsection{Data Sources and Simulators}
\label{app:data_construction}

We obtain the source datasets for all four tasks from the official LeWM release~\cite{lewm}.
Stable World Models 0.0.6~\cite{swm} provides the common interface for environment management, rendering, trajectory replay, and planning evaluation.
We fix the simulator software and task configurations throughout data construction and evaluation.

\paragraph{TwoRoom.}
For TwoRoom, we use the environment implementation in Stable World Models 0.0.6~\cite{swm}.
We replay each released trajectory from its recorded initial state using the original action sequence.
The resulting agent positions and sampled images match the released data.
The dataset contains 10,000 episodes, 920,809 observations, and 910,809 control steps.

\paragraph{Reacher.}
For Reacher, we regenerate image trajectories from the dataset released with LeWM~\cite{lewm} in the DeepMind Control Suite~\cite{dmcontrol} using dm-control 1.0.45 and MuJoCo 3.12.0~\cite{mujoco}.
Each episode is regenerated from its recorded initial joint positions, velocities, and Cartesian target position by continuously executing the original action sequence and recording image observations.
The resulting dataset contains 10,000 episodes, 2,010,000 observations, and 2,000,000 control steps.

\paragraph{PushT.}
For PushT, we use the Stable World Models implementation with Pymunk 7.3.0.
The expert dataset released with LeWM~\cite{lewm} contains 18,685 episodes, 2,336,736 observations, and 2,318,051 control steps.

\paragraph{Cube.}
For Cube, we use the expert dataset released with LeWM~\cite{lewm} and replay its trajectories in OGBench 1.2.1~\cite{ogbench} with MuJoCo 3.12.0.
Each episode is replayed continuously from its recorded initial generalized coordinates and velocities using its original 200-action sequence.
An episode is excluded if the replayed cube position differs from the recorded position by more than $1\,\mathrm{cm}$ in any coordinate at any step.
This removes 20 episodes, leaving 9,980 episodes comprising 2,005,980 image observations and 1,996,000 control steps.

\subsection{Episode Partitions and Data Preprocessing}
\label{app:partitions_preprocessing}

For each task, source episodes are partitioned into 90\% training and 10\% validation episodes using split seed 3072.
The assignments are fixed across world-model training runs.

All world models process images at a resolution of $224\times224$ using ImageNet channel means and standard deviations for normalization.

Each modeled transition spans five consecutive low-level control steps.
Its action input is formed by concatenating the five intervening actions in temporal order.
Before concatenation, each low-level action coordinate is standardized using its mean and sample standard deviation estimated from finite control rows in the training episodes.
The same statistics are used for validation and planning, and planned actions are transformed back to environment units before execution.

\section{UniTra Implementation Details}
\label{app:unitra_implementation}

UniTra implements the forward, inverse, and backward formulations with a shared transition model.
We describe its architecture and training procedure, including the prediction of masked components and cross-formulation consistency.

\subsection{Architecture and Dynamics Readouts}
\label{app:architecture_readouts}

\paragraph{Observation encoder.}
Following LeWM~\cite{lewm}, we implement the observation encoder $E$ with a randomly initialized ViT-tiny/14 backbone and a two-layer MLP projector.
The projector maps the final CLS feature to $z_t\in\mathbb{R}^{192}$ through a hidden layer of width 2048 with BatchNorm~\cite{batchnorm} and GELU.
The encoder is trained jointly with the transition model.

\paragraph{Input projectors.}
The projectors $G_z$ and $G_a$ map latent states and action blocks, respectively, into a common 192-dimensional token space.
The initial and resulting latent states share the linear projector $G_z$.
The action projector $G_a$ consists of a channel-preserving pointwise convolution followed by a two-layer MLP with hidden width 768 and SiLU.
The action-block dimension $d_{\mathrm a}$ is 10 for TwoRoom, Reacher, and PushT, and 25 for Cube.

\paragraph{Transition Transformer.}
We implement $\phi$ as a six-layer pre-norm Transformer with 192-dimensional tokens and 16 attention heads of dimension 64.
The feed-forward layers have hidden width 2048 with GELU activations, and dropout is set to 0.1.
The Transformer uses learned role, temporal-slot, and absolute-position embeddings.
The final hidden state of a shared learned query token, after LayerNorm~\cite{layernorm}, gives the transition representation $h_t^{(r)}$.

\paragraph{Transition predictor.}
The transition predictor $\pi$ is a shared linear readout that maps each query representation $h_t^{(r)}$ to the full transition prediction $(\hat z_t^{(r)},\hat a_t^{(r)},\hat z_{t+1}^{(r)})$, with output dimension $384+d_{\mathrm a}$.
The formulation-specific readouts $\pi_r$ select the resulting-state, action, and initial-state components for forward, inverse, and backward prediction, respectively.

\subsection{Training Sequences and Supervision}
\label{app:transition_context}

At each training step, we draw a minibatch of clips from the training trajectories.
Each clip contains four observations spaced five control steps apart and the three intervening action blocks.
The encoded states and actions define three transitions $\tau_i=(z_i,a_i,z_{i+1})$, $i\in\{0,1,2\}$.
For each clip, we construct one training window at each of three lengths, $L=1,2,3$.
Each window yields three views corresponding to $\mathcal{F}$, $\mathcal{I}$, and $\mathcal{B}$, producing nine views per clip.

\paragraph{Single-transition windows ($L=1$).}
We uniformly select one of $\tau_0$, $\tau_1$, and $\tau_2$.
The selected transition is the queried transition.

\paragraph{Two-transition windows ($L=2$).}
We uniformly select either $(\tau_0,\tau_1)$ or $(\tau_1,\tau_2)$.
The first transition provides temporal context, and the second is queried.

\paragraph{Three-transition windows ($L=3$).}
We use the complete window $(\tau_0,\tau_1,\tau_2)$.
The first two transitions provide temporal context for the queried transition $\tau_2$.

\paragraph{Conditional views.}
Let $\tau_j=(z_j,a_j,z_{j+1})$ denote the queried transition.
The $\mathcal{F}$ view replaces $z_{j+1}$ with a learned mask $m_{\mathcal{F}}$, the $\mathcal{I}$ view replaces $a_j$ with $m_{\mathcal{I}}$, and the $\mathcal{B}$ view replaces $z_j$ with $m_{\mathcal{B}}$.
These masks have the dimensions of their corresponding components and are applied before input projection.
In windows with temporal context, we also replace the preceding transition's resulting-state copy of $z_j$ with $m_{\mathcal{F}}$ in the $\mathcal{B}$ view to prevent information leakage from the prediction target through the history.

\paragraph{Query and prediction supervision.}
We project the masked components and arrange their tokens chronologically, with initial-state, action, and resulting-state tokens for each transition.
Appending the shared learned query gives a sequence of $3L+1$ tokens.
The query representation is passed to the linear readout $\pi$.
For each view, prediction loss is computed only over the output component selected by its formulation, using the corresponding value in $\tau_j$ as the target.
Squared errors are averaged over that component's coordinates and then over formulations and sampled windows.

\paragraph{Cross-formulation consistency.}
For each window length $L\in\{1,2,3\}$, the $\mathcal{F}$, $\mathcal{I}$, and $\mathcal{B}$ query representations from the same sampled window form a consistency group.
We compute consistency over the three pairs of normalized representations within each group, then average the group losses across clips and window lengths.

\subsection{Training Configuration}
\label{app:unitra_training}

We use a consistency weight of 1 and a SIGReg weight of $0.09$.
SIGReg follows the implementation of LeWM~\cite{lewm} and is applied to the observation latents.

For each task, we train UniTra with three random seeds: 15, 70, and 87.
All UniTra parameters are optimized with AdamW~\cite{adamw} using a learning rate of $5\times10^{-5}$, weight decay $10^{-3}$, and batches of 128 training clips.
Training uses BF16 mixed precision and global gradient-norm clipping at 1.
Training clips are reshuffled at each epoch, and incomplete batches are discarded.

The learning-rate schedule is defined over 100 epochs of optimizer updates.
The learning rate increases linearly from zero to the base learning rate over the first $1\%$ of scheduled updates, followed by cosine decay toward zero over the remaining scheduled updates.
Each run is trained for 10 epochs, and the checkpoint at the end of epoch 10 is used for evaluation.

\section{Baseline Details}
\label{app:baseline_details}

We consider LeWM~\cite{lewm}, DINO-WM~\cite{dinowm}, PLDM~\cite{pldm}, SMWM~\cite{smwm}, and a random-action policy.
We use the released implementations of LeWM and SMWM, and the DINO-WM and PLDM reference implementations accompanying LeWM~\cite{lewm}.
We retrain all four world models on the task datasets using training seeds 15, 70, and 87.

\subsection{Random}
\label{app:baseline_random}

At each low-level control step, the random policy samples each action coordinate independently and uniformly within the environment's bounds.
The sampled action is executed for one control step, and a new action is sampled at the next step.

\subsection{LeWM}
\label{app:baseline_lewm}

We use the released LeWM implementation~\cite{lewm}, which jointly learns observation representations and forward dynamics.
A randomly initialized ViT-tiny/14 encoder and an MLP projector produce 192-dimensional observation embeddings.
A six-layer causal Transformer predicts subsequent embeddings from three-frame histories, with action conditioning through AdaLN-Zero~\cite{dit}.
Training combines mean squared error over the three next-state predictions in each four-frame clip with SIGReg~\cite{lejepa} regularization of the observation embeddings, weighted by $0.09$.

We use AdamW with learning rate $5\times10^{-5}$, weight decay $10^{-3}$, and batches of 128 clips.
The learning-rate schedule has a 100-epoch horizon, with linear warmup over the first $1\%$ of scheduled updates followed by cosine decay.
Training ends after 10 epochs, and the final checkpoint is evaluated.

\subsection{DINO-WM}
\label{app:baseline_dinowm}

For DINO-WM~\cite{dinowm}, we use the reference implementation accompanying LeWM~\cite{lewm}, with image and action inputs.
Its frozen DINOv2 ViT-S/14 encoder~\cite{dinov2} produces 256 patch features of width 384 per image.
DINOv2 builds on image-level self-distillation in DINO~\cite{dino} and masked patch prediction in iBOT~\cite{ibot}; the separation of visual pretraining from control learning is also explored in R3M~\cite{r3m}.
Action embeddings are concatenated to each patch feature, and a six-layer causal predictor processes three-frame histories.
The action embedder and predictor are trained by minimizing mean squared error between predicted and target visual patch features.

We use AdamW with learning rate $5\times10^{-4}$, zero weight decay, and batches of 32 clips.
The learning rate follows cosine decay over 10 epochs, and the final checkpoint is evaluated.

\subsection{PLDM}
\label{app:baseline_pldm}

For PLDM~\cite{pldm}, we use the publicly released reference implementation and loss configuration accompanying LeWM~\cite{lewm}.
The model jointly trains a randomly initialized ViT-tiny/14 encoder, an MLP projector producing 192-dimensional observation embeddings, and a six-layer action-conditioned causal Transformer with three-frame histories.
Its objective combines latent prediction mean squared error with variance--covariance regularization inspired by VICReg~\cite{vicreg} and temporal constraints.
The covariance penalty shares the feature-decorrelation motivation of Barlow Twins~\cite{bt}.
The batchwise variance, temporal variance, covariance, and temporal alignment terms have weights $18$, $0.7$, $12$, and $0.2$, respectively.

PLDM uses the same optimizer, learning rate, weight decay, batch size, and learning-rate schedule as LeWM.
Training ends after 10 epochs, and the final checkpoint is evaluated.

\subsection{SMWM}
\label{app:baseline_smwm}

\begin{table*}[t]
    \centering
    \small
    \caption{Planning success rates ($\%$) averaged over training seeds 15 and 87, with 500 evaluation rollouts per method and task.}
    \label{tab:matched_seed_comparison}
    \begin{tabular}{@{}l*{4}{rr}@{}}
        \toprule
        & \multicolumn{2}{c}{30 steps}
        & \multicolumn{2}{c}{50 steps}
        & \multicolumn{2}{c}{70 steps}
        & \multicolumn{2}{c}{90 steps} \\
        \cmidrule(lr){2-3}
        \cmidrule(lr){4-5}
        \cmidrule(lr){6-7}
        \cmidrule(lr){8-9}
        Task
        & SMWM & UniTra
        & SMWM & UniTra
        & SMWM & UniTra
        & SMWM & UniTra \\
        \midrule
        TwoRoom
        & \textbf{99.0} & 89.4
        & \textbf{99.6} & 91.6
        & \textbf{99.6} & 91.8
        & \textbf{99.6} & 92.2 \\
        Reacher
        & 38.0 & \textbf{56.4}
        & 62.8 & \textbf{82.0}
        & 76.8 & \textbf{89.4}
        & 89.2 & \textbf{96.2} \\
        PushT
        & \textbf{83.6} & 76.2
        & 85.8 & \textbf{86.0}
        & 86.2 & \textbf{87.4}
        & 86.4 & \textbf{89.0} \\
        Cube
        & 79.0 & \textbf{80.8}
        & 79.6 & \textbf{81.4}
        & 79.6 & \textbf{81.4}
        & 79.8 & \textbf{81.4} \\
        \bottomrule
    \end{tabular}
\end{table*}

We use the released SMWM planning implementation~\cite{smwm}, which combines forward dynamics learning with inverse action prediction.
Inverse supervision encourages action-relevant representations, a principle also explored by WAM~\cite{wam}.
A randomly initialized ViT-tiny/14 encoder and an MLP projector produce 192-dimensional observation embeddings.
The six-layer forward predictor conditions on a single observation embedding and its action block.
An inverse MLP with two hidden layers of width 256 and ReLU activations predicts the action block from the two endpoint embeddings.
Training uses two-observation transitions and combines forward latent prediction mean squared error with weighted inverse action-prediction mean squared error; both losses update the observation encoder.
The inverse-loss weights are $0.1$, $5$, $30$, and $1$ for TwoRoom, Reacher, PushT, and Cube, respectively.

We use AdamW with learning rate $10^{-4}$, weight decay $10^{-3}$, and batches of 256 transitions.
The learning-rate schedule spans 10 epochs, with linear warmup over the first $1\%$ of updates followed by cosine decay, and the final checkpoint is evaluated.
We observe lower planning success for SMWM trained with seed 70 on TwoRoom and Reacher, with a particularly large gap on Reacher.
At an interaction budget of 90 low-level control steps, its Reacher success rate is $24.8\%$.
To provide a competitive SMWM reference while maintaining a consistent training-seed set across tasks, we use seeds 15 and 87 for the SMWM entries in Table~\ref{tab:Tab1} of the main paper.

Each trained model is evaluated on 250 trials per task.
The SMWM entries therefore average two training runs, comprising 500 evaluation rollouts per task, while the other world-model entries follow the three-run aggregation described in Section~4.2 of the main paper, comprising 750 rollouts per task.
Table~\ref{tab:matched_seed_comparison} additionally compares UniTra and SMWM across interaction budgets using the same training seeds, 15 and 87, with 500 evaluation rollouts per method and task.

\section{Evaluation Protocols}
\label{app:evaluation_protocols}

This section describes the planning protocol for all four tasks, physical state readout on PushT, and goal-conditioned action selection on PushT.

\subsection{Goal-Conditioned Planning}
\label{app:planning_evaluation}

For UniTra, the $\mathcal{F}$ rollout uses prediction windows containing one, two, and three transitions at its first three steps, respectively, and retains the latest three transitions thereafter.

For world-model planning, CEM optimizes five action blocks at each planning call, corresponding to 25 low-level control steps.
We use 300 candidate sequences per iteration, 30 iterations, and 30 elites.
The sampling distribution is a diagonal Gaussian initialized with zero mean and unit standard deviation in standardized action coordinates.
Each iteration updates its mean and standard deviation from the elites, and the final mean defines the action sequence to execute.

We execute the full optimized plan and then replan from the newly observed image.
Task success is checked after every low-level control step, including within an action block.
Planning evaluation uses five fixed seeds: 271795884, 895953306, 2044133302, 46805754, and 806444024, with 50 trials per seed.

\subsection{Physical State Readout}
\label{app:physical_state_readout}

For both UniTra and LeWM, we fit a separate physical-state probe for each property using a 192-dimensional hidden representation.
For UniTra, this feature is the query representation $h_t^{(\mathcal{F})}$ produced by the transition Transformer $\phi$ after its final LayerNorm and before the linear readout $\pi$.
For LeWM, we use the final normalized Transformer feature at the last context position, before the prediction projection.

The probe panel contains 1,024 fitting clips, 256 validation clips, and 512 test clips, with one clip per episode selected using a fixed sampling seed of 15.
Fitting and validation clips come from distinct episodes in the world-model training partition, while test clips come from its validation partition.
Block orientation is represented by $(\sin\theta,\cos\theta)$, and probe inputs and target coordinates are standardized using fitting-set means and standard deviations.

Linear probes use ridge regression~\cite{ridgeregression} with a regularization coefficient of $1$, selected by validation MSE.
The MLP has one hidden layer of width 256 with GELU activation and a linear output layer.
It is trained to minimize standardized target MSE using AdamW with learning rate $10^{-3}$, weight decay $10^{-4}$, and batch size 256.
MLP training runs for at most 200 epochs, with early stopping after 25 epochs without validation improvement; the checkpoint with the lowest validation MSE is evaluated.
For each property, test MSE is averaged over target coordinates and clips, and Pearson correlation is computed per coordinate and then averaged.

\subsection{Goal-Conditioned Action Selection}
\label{app:action_selection}

We examine whether latent goal distances identify action sequences that end closer to the goal in physical space.
For each starting state, we sample 31 sequences from a standard normal distribution and include one zero sequence, all in standardized action coordinates.
Before executing each candidate, we reset the simulator with the same seed for that starting state and restore the recorded state and goal.
We then render the initial observation for prediction and execute the sequence for its full horizon, continuing after an intermediate success.
For candidates tied at the minimum latent cost, we average their physical goal distances.

\end{document}